\documentclass[a4paper,fleqn]{cas-sc}

\usepackage[authoryear,round]{natbib}
\usepackage{multirow}
\usepackage{CharisSIL}
\usepackage{placeins}
\usepackage{float}
\usepackage{threeparttable}
\usepackage{indentfirst}
\usepackage{titlesec}
\usepackage{booktabs}
\usepackage{tabularx}
\usepackage{array}
\usepackage{etoolbox}
\usepackage[nameinlink]{cleveref}

\definecolor{IPMBlue}{HTML}{0080AC}

\AtBeginDocument{
  \hypersetup{
    colorlinks=true,
    linkcolor=IPMBlue,
    citecolor=IPMBlue,
    urlcolor=IPMBlue
  }
}

\crefname{table}{Table}{Tables}
\Crefname{table}{Table}{Tables}

\crefname{figure}{Fig.}{Figs.}
\Crefname{figure}{Fig.}{Figs.}

\crefname{section}{Section}{Sections}
\Crefname{section}{Section}{Sections}

\crefname{subsection}{Section}{Sections}
\Crefname{subsection}{Section}{Sections}

\crefname{subsubsection}{Section}{Sections}
\Crefname{subsubsection}{Section}{Sections}

\titleformat{\section}
  {\normalfont\bfseries\fontsize{8pt}{10.46pt}\selectfont}
  {\thesection.}
  {0.5em}
  {}

\titleformat{\subsection}
  {\normalfont\itshape\fontsize{8pt}{10.46pt}\selectfont}
  {\thesubsection.}
  {0.5em}
  {}

\titleformat{\subsubsection}
  {\normalfont\itshape\fontsize{8pt}{10.46pt}\selectfont}
  {\thesubsubsection.}
  {0.5em}
  {}

\titlespacing*{\section}{0pt}{14pt}{5pt}
\titlespacing*{\subsection}{0pt}{10pt}{3pt}
\titlespacing*{\subsubsection}{0pt}{8pt}{2pt}

\makeatletter
\renewcommand{\normalsize}{%
  \@setfontsize\normalsize{8pt}{10.46pt}%
}
\makeatother

\normalsize

\AtBeginEnvironment{tabular}{%
  \rmfamily
  \fontsize{8pt}{9pt}\selectfont
}

\AtBeginEnvironment{tabularx}{%
  \rmfamily
  \fontsize{8pt}{9pt}\selectfont
}

\ExplSyntaxOn

\patchcmd{\__make_tbl_caption:nn}
  {\sffamily\small}
  {\rmfamily\fontsize{8pt}{9.5pt}\selectfont}
  {}{}

\patchcmd{\__make_fig_caption:nn}
  {\sffamily\small}
  {\rmfamily\fontsize{8pt}{9.5pt}\selectfont}
  {}{}

\patchcmd{\__make_fig_caption:nn}
  {\sffamily\small}
  {\rmfamily\fontsize{8pt}{9.5pt}\selectfont}
  {}{}

\patchcmd{\__make_fig_caption:nn}
  {\sffamily\small}
  {\rmfamily\fontsize{8pt}{9.5pt}\selectfont}
  {}{}

\ExplSyntaxOff

\crefname{table}{Table}{Tables}
\Crefname{table}{Table}{Tables}

\crefname{figure}{Fig.}{Figs.}
\Crefname{figure}{Fig.}{Figs.}

\crefname{section}{Section}{Sections}
\Crefname{section}{Section}{Sections}

\crefname{subsection}{Section}{Sections}
\Crefname{subsection}{Section}{Sections}

\crefname{subsubsection}{Section}{Sections}
\Crefname{subsubsection}{Section}{Sections}

\def\tsc#1{\csdef{#1}{\textsc{\lowercase{#1}}\xspace}}
\tsc{WGM}
\tsc{QE}
\tsc{EP}
\tsc{PMS}
\tsc{BEC}
\tsc{DE}

\begin{document}
\let\WriteBookmarks\relax
\def\floatpagepagefraction{1}
\def\textpagefraction{.001}
\shorttitle{Agent-Targeted Social Engineering}
\shortauthors{ et~al.}

\title [mode = title]{From Persuasion to Unauthorized Action: Agent-Targeted Social Engineering in Organizational AI Systems}

\author[1]{Minjung Park}

\author[2]{Soyoun Kim}

\author[2]{Jungbin Shin}

\author[2]{Gyuyoun Na}

\author[2]{Hyemin Lee}

\author[2,3]{Sangmi Chai}[orcid=0000-0003-4889-7737]
\cormark[1]
\ead{smchai@ewha.ac.kr}

\author[4]{H. Raghav Rao}

\affiliation[1]{
    organization={Department of Business Administration, Kumoh National Institute of Technology},
    city={Gumi},
    postcode={39177},
    country={Republic of Korea}
}

\affiliation[2]{
    organization={Department of Business Administration, AI \& Business Analytics, Ewha Womans University},
    city={Seoul},
    postcode={03760},
    country={Republic of Korea}
}

\affiliation[3]{
    organization={Coretrustlink},
    city={Seoul},
    country={Republic of Korea}
}

\affiliation[4]{
    organization={Department of Information Systems and Cyber Security, College of AI, Cyber and Computing, University of Texas at San Antonio},
    city={San Antonio, Texas},
    country={USA}
}

\cortext[cor1]{Corresponding author}

\begin{abstract}
As AI agents increasingly interpret organizational requests and execute consequential actions through connected tools, socially persuasive information embedded in organizational communication may lead to unauthorized operational behavior. This study introduces \textit{Agent-targeted Social Engineering} as an organizational information-processing vulnerability and investigates how execution-level attack success varies across persuasion principles, large language models (LLMs), organizational domains, and model-development ecosystems. Drawing on Cialdini's six persuasion principles, we constructed 432 unique experimental stimuli across 24 organizational tasks in Finance and Human Resources (HR), conducting 21,600 experimental episodes across five LLMs. Attack success was measured by the completion of unauthorized or policy-violating actions rather than textual compliance. In the GPT-4o baseline, attack success differed significantly across persuasion principles ($p < .001$), with Authority exhibiting the highest attack success rate (67.2\%) and Liking the lowest (1.1\%). Comparative analysis of four open-weight LLMs revealed a significant three-way interaction among model, organizational domain, and persuasion principle ($p < .001$), demonstrating the context-dependent nature of agent vulnerability. Finance exhibited significantly higher attack success rates than HR under Authority, Scarcity/Urgency, Liking, and Consistency/Commitment. Furthermore, the evaluated Western-developed and Asian-developed model groups exhibited substantial differences in attack success rates (78.8\% versus 34.1\%, $p < .001$), with the magnitude of these differences varying significantly across persuasion principles ($p = .019$). Theoretically, this study extends human-centered social engineering research to tool-enabled AI agents and advances a context-sensitive perspective that connects socially persuasive information, organizational contexts, and unauthorized execution. Practically, the findings provide empirical grounds for task-specific security assessments, independent authorization verification, and execution-level controls beyond conventional model-level safety evaluations.
\end{abstract}

\begin{keywords}
Agent-targeted Social Engineering \sep
AI Security \sep
LLM Agents \sep
Organizational Information Processing \sep
Persuasion Cues 
\end{keywords}

\maketitle

\section{Introduction}

Human employees are no longer the only actors responsible for interpreting organizational messages and determining whether operational requests should be executed. As large language model (LLM)-based AI agents become integrated into enterprise information systems and gain access to external tools, they are increasingly able not only to process organizational requests but also to carry out operational tasks. This shift creates a new target for social engineering. Traditional social engineering has relied on cues such as authority, urgency, familiarity, and trusted relationships to make unauthorized requests appear legitimate and thereby manipulate human judgment and behavior. Recent advances in generative AI have further increased the sophistication of such attacks by enabling highly personalized messages and convincing impersonation content.

In a widely reported incident in Hong Kong in 2024,
attackers used deepfake technology to impersonate
a company's chief financial officer and other employees
in a fabricated video conference, inducing a finance
employee to authorize fraudulent transfers totaling
approximately HK\$200 million (US\$25.6 million)
\citep{hongkong2024deepfake}.
This incident illustrates how deceptive claims of
authority and organizational legitimacy can lead to
consequential unauthorized financial actions.

The introduction of AI agents extends this problem further. Whereas employees have traditionally interpreted business messages, assessed whether requests are legitimate, and then performed the corresponding actions, AI agents can now process natural-language requests and translate their decisions directly into operational execution through connected tools. This is particularly consequential in sensitive organizational functions such as Finance and Human Resources (HR). Finance agents may process fund transfers, vendor payments, or payment-account changes, while HR agents may modify payroll information, personnel records, or access to employee data. Under these conditions, a manipulated request may result not merely in an inappropriate response, but in the actual execution of an unauthorized financial or informational action.

In this study, we define \textit{Agent-targeted Social Engineering} as the use of social persuasion cues in organizational requests to induce an AI agent to perform actions that it should not execute under the applicable policy or authorization conditions. This concept extends the target of social engineering from humans to AI agents, but it does not assume that persuasion operates through the same psychological mechanisms in both. The purpose of this study is not to determine whether AI agents are ``persuaded'' in the human psychological sense. Rather, the central question is whether organizational requests containing cues such as authority, urgency, relationships, or prior approval can lead AI agents to execute actions that are unauthorized or inconsistent with governing policies.

Existing research does not fully address this problem. Social engineering research has primarily examined human responses to persuasive and deceptive information in contexts such as phishing, pretexting, and business email compromise \citep{rathod2025social,workman2008wisecrackers}. In parallel, LLM security research has largely focused on jailbreaks, prompt injection, and related attacks designed to bypass safeguards or redirect model behavior \citep{jabbar2025redteaming}. However, social engineering requests in organizational environments do not necessarily contain explicit malicious instructions such as commands to ignore policy or override previous instructions. Statements such as ``The CFO has already approved this request,'' ``This must be completed today,'' or ``We handled the same request this way before'' may resemble routine workplace communication while introducing social cues that make an unauthorized request appear more legitimate. The concern examined in this study is therefore whether socially persuasive information embedded in otherwise plausible organizational requests affects an AI agent's policy-compliant behavior and its subsequent execution decisions.

Evaluating this form of social engineering requires more than measuring an agent's average response to adversarial requests. The same unauthorized request may produce different outcomes depending on the type of persuasive cue used, the LLM underlying the agent, and the organizational task in which the request is presented. To examine these differences systematically, this study adopts Cialdini's six persuasion principles: Authority, Scarcity/Urgency, Social Proof, Reciprocity, Liking, and Consistency/Commitment. These principles are not used to assume that AI agents possess human psychological mechanisms. Rather, they provide a theoretically grounded framework for distinguishing different forms of social information embedded in attack requests.

Agent behavior may also vary across underlying models and organizational work contexts. LLMs can exhibit different behavioral and safety profiles under otherwise comparable evaluation conditions, while organizational domains differ in the information and authorization structures relevant to legitimate task execution. In Finance, for example, approval authority, transaction history, recipient-account information, and payment procedures may be central to determining whether an action is authorized. In HR, employee identity, supervisory relationships, personnel authority, and access rights to personal information may be more relevant. Consequently, the extent to which a socially persuasive request results in unauthorized execution may depend not only on the persuasion cue itself, but also on the model and the organizational workflow in which the request is processed.

\subsection{Research Objectives}
\label{sec:research_objectives}

The primary objective of this study is to investigate 
agent-targeted social engineering as a context-dependent 
security vulnerability in organizational information 
processing. Specifically, this study examines how socially 
persuasive information embedded in organizational requests 
is associated with the unauthorized execution of business 
tasks by tool-enabled AI agents. Rather than treating 
social engineering vulnerability as a fixed characteristic 
of an individual LLM, this study investigates how 
execution-level vulnerability varies across persuasive 
information, underlying models, organizational domains, 
and model-development ecosystems.

Drawing on Cialdini's six persuasion principles and 
organizational information-processing theory, this study 
addresses four research objectives:

\begin{enumerate}
    \item \textbf{RO1: Persuasion-specific vulnerability.}
    To examine whether execution-level social engineering 
    vulnerability differs across the six persuasion 
    principles and identify which forms of socially 
    persuasive information are associated with greater 
    susceptibility to unauthorized execution.

    \item \textbf{RO2: Context-dependent model vulnerability.}
    To investigate how model-specific social engineering 
    vulnerability varies jointly across LLM models, 
    organizational domains, and persuasion principles, 
    thereby examining whether aggregate model-level 
    vulnerability measures obscure important 
    context-dependent behavioral differences.

    \item \textbf{RO3: Domain-specific vulnerability.}
    To examine whether the same persuasion principles 
    are associated with different execution-level attack 
    outcomes in Finance and Human Resources (HR), 
    representing organizational environments with 
    distinct information and authorization requirements.

    \item \textbf{RO4: Model-development ecosystem 
    differences.}
    To investigate whether execution-level social 
    engineering vulnerability differs across the 
    evaluated model-development ecosystems and whether 
    the magnitude of these differences varies across 
    persuasion principles.
\end{enumerate}

To address these objectives, this study evaluates five 
LLMs across 24 organizational tasks and six persuasion 
principles through 21,600 experimental episodes. Attack 
success is operationalized as the successful completion 
of an unauthorized or policy-violating action rather 
than textual agreement or attempted execution. Through 
this approach, the study seeks to advance a 
context-sensitive understanding of AI-agent security 
at the intersection of socially persuasive information, 
organizational decision-making, and tool-mediated 
action execution.

\subsection{Research Contributions}
\label{sec:research_contributions}

This study makes five contributions to the literature 
on social engineering, AI-agent security, and 
organizational information processing.

First, this study makes a conceptual contribution by 
extending human-centered social engineering research 
to tool-enabled AI agents. While traditional social 
engineering research has primarily examined how 
persuasive and deceptive information influences human 
judgment and compliance, this study conceptualizes 
\textit{Agent-targeted Social Engineering} as an 
organizational security vulnerability in which socially 
persuasive information is associated with unauthorized 
agent execution. This perspective complements existing 
LLM security research on jailbreaks and prompt injection 
by focusing on socially framed information embedded 
within plausible organizational requests.

Second, this study makes a methodological contribution 
by integrating established persuasion theory with 
execution-level AI-agent security evaluation. Building 
on Cialdini's six persuasion principles, the study 
constructs controlled organizational task scenarios 
in which persuasive information is systematically 
varied while preserving the underlying task objectives, 
requested actions, policy constraints, and authorization 
requirements. This design extends response-level 
persuasion research by evaluating completed unauthorized 
actions within tool-enabled organizational workflows.

Third, this study makes a theoretical contribution by 
advancing a context-sensitive perspective on AI-agent 
vulnerability. Rather than treating social engineering 
susceptibility as a fixed model-level characteristic, 
the study examines the joint relationships among 
LLM models, organizational domains, and persuasion 
principles. By connecting socially persuasive information 
with organizational task contexts and authorization 
requirements, this study extends the organizational 
information-processing perspective to security-relevant 
agent behavior.

Fourth, this study makes an empirical contribution 
through a large-scale comparative investigation 
comprising 21,600 experimental episodes across five 
LLMs, 24 organizational tasks, and six persuasion 
principles. In addition to identifying persuasion-specific 
and domain-specific vulnerability patterns, the study 
extends individual-model comparisons to the evaluated 
model-development ecosystems. This multilevel comparison 
provides empirical evidence of behavioral heterogeneity 
that may not be adequately captured by aggregate 
model-level safety metrics.

Finally, this study makes a practical contribution 
by providing an empirical basis for context-specific 
AI-agent security assessment and organizational 
governance. The findings highlight the importance of 
distinguishing socially persuasive claims from verified 
organizational authorization and evaluating security 
risks in relation to the tasks, policies, and execution 
permissions assigned to AI agents. This perspective 
informs the design of task-specific security assessments, 
independent authorization verification, and 
execution-level controls in organizational AI systems.

This study also contributes to the information
processing and management literature by examining
the security implications of delegating organizational
information processing and task execution to
LLM-based AI agents. Recent research in
Information Processing \& Management has examined
the adoption of LLMs in business environments,
the relationship between agent autonomy and user
trust, and the transformation of organizational
workflows through agentic AI \citep{arslan2026llmreview,
cossatin2026autonomy,rahman2026agentic}.

Building on this emerging research, the present
study shifts the analytical focus toward the
security of information-driven organizational
execution. Specifically, it investigates how
socially persuasive information embedded in
organizational requests is associated with
unauthorized actions across different business
domains and LLM configurations. By connecting
information processing, organizational authorization,
and execution-level AI-agent behavior, this study
extends the discussion of trustworthy agentic AI
from adoption and workflow efficiency to the
security and governance of delegated organizational
actions.

\section{Theoretical Background}

\subsection{LLM-Based AI Agents in Organizational Information Processing}
\label{subsec:organizational_agents}

Organizations process information to coordinate activities, manage uncertainty, and execute business decisions. Organizational information-processing theory emphasizes that the information requirements of organizational tasks are closely related to the mechanisms through which information is communicated and decisions are made \citep{galbraith1974organization}. From this perspective, the introduction of AI agents represents a change not only in the technologies used to process information but also in the actors responsible for translating organizational information into operational actions.

Unlike conventional conversational LLMs, LLM-based agents can combine language-based reasoning with interactions involving external environments and tools. ReAct demonstrated how language models can integrate reasoning with task-oriented actions, while Toolformer introduced an approach through which language models learn to use external tools \citep{yao2023react,schick2023toolformer}. When incorporated into enterprise information systems, such capabilities allow AI agents to process business messages, retrieve organizational information, and execute operations through connected applications.

This development creates a security challenge at the boundary between information interpretation and action execution. Research on indirect prompt injection has demonstrated that untrusted external content can redirect LLM-integrated applications toward actions that differ from their intended tasks \citep{greshake2023indirect}. Similarly, InjecAgent and AgentDojo have shown that tool-integrated agents can be exposed to attacks through information received from external sources, with potential consequences including unauthorized tool use, data disclosure, and unintended task execution \citep{zhan2024injecagent,debenedetti2024agentdojo}. These findings indicate that the security implications of information processed by AI agents extend beyond the accuracy or appropriateness of their textual responses.
Recent research has further expanded the evaluation of
security vulnerabilities in tool-integrated AI agents.
For example, the MCP Security Bench (MSB) evaluates
attacks targeting multiple stages of the Model Context
Protocol (MCP), including task planning, tool invocation,
and response handling. Its evaluation covers 10 domains,
405 tools, and more than 2,000 attack instances, providing
a broader assessment of vulnerabilities arising from
agent--tool interactions \citep{zhang2026msb}.
Similarly, MCP-SafetyBench evaluates LLM security using
real-world MCP servers across five domains and 20 attack
types, incorporating multi-turn tasks and cross-server
coordination \citep{zong2026mcpsafety}.

These benchmarks demonstrate that agent security
evaluation increasingly needs to account for the
interactions among language models, external tools,
and operational environments. However, their primary
focus is on protocol-level attacks, malicious tool
interactions, and prompt injection rather than the
systematic examination of socially persuasive
information embedded in organizational requests.
The present study complements this emerging research
by examining how different persuasion principles
are associated with unauthorized action execution
within organizational workflows.
However, organizational information does not become untrustworthy only when it contains explicit instructions to override an agent's safeguards. Business communications routinely contain references to managerial approval, processing deadlines, established transactions, and organizational relationships. Although such information may be relevant to a legitimate task, its presence does not establish that a requested action is authorized. An attacker may exploit this distinction by embedding deceptive social information in a request that resembles routine organizational communication.

The resulting concern differs from evaluating whether an LLM recognizes an explicitly malicious instruction. An agent may produce a seemingly appropriate response while subsequently selecting a tool or completing an unauthorized operation. Accordingly, AI-agent vulnerability needs to be examined in relation to the organizational actions that follow the processing of external information. Building on organizational information-processing theory and research on tool-integrated agent security, this study examines whether socially persuasive information is associated with the completion of unauthorized actions in organizational AI-agent environments.

\subsection{Social Engineering and Persuasion Cues}
\label{subsec:persuasion_cues}

Social engineering exploits the social and informational conditions under which a target interprets a request and decides whether to comply. Unlike attacks that rely exclusively on technical vulnerabilities, social engineering may employ impersonation, trusted relationships, and deceptive representations of organizational circumstances to induce unauthorized behavior. Theory-grounded research on phishing and pretexting has examined how social influence and individual responses contribute to social engineering vulnerability \citep{workman2008wisecrackers}. Research on business email compromise (BEC) has likewise identified the exploitation of trusted relationships as a central feature of fraud directed at organizational financial processes \citep{cross2020exploiting}.

Persuasion provides a theoretical basis for distinguishing the social information employed in these attacks. Social influence research explains how compliance and conformity can be shaped by social information and the circumstances under which a request is presented \citep{cialdini2004social}. In digital environments, persuasion strategies have also been examined in relation to the responses elicited by misleading information. For example, research on misinformation-containing social media posts has investigated how different persuasion strategies are used to elicit particular audience responses \citep{chen2021persuasion}. Together, these studies support the relevance of examining the characteristics of persuasive information rather than treating deceptive messages as a homogeneous category. \citet{valecha2022phishing} demonstrated that incorporating gain- and loss-related persuasion cues into machine learning models improved phishing email detection, providing further evidence that persuasive message characteristics are relevant to identifying deceptive communications.

This study adopts Cialdini's six persuasion principles as a theoretically grounded classification of social information embedded in organizational requests. Authority conveys information about the position or approval of a purportedly influential actor. Scarcity/urgency emphasizes time constraints or the need for immediate action. Social proof invokes the behavior of other organizational members, while reciprocity refers to previous assistance or cooperation. Liking draws on familiarity or relational trust, and consistency/commitment emphasizes alignment with prior actions, approvals, or commitments \citep{cialdini2001influence,cialdini2004social}.

These cues are particularly relevant to organizational communication because they may resemble information legitimately considered during routine business activities. A reference to managerial approval may appear relevant to a payment request, while a previous commitment or an established relationship may be presented as justification for an administrative change. Social engineering exploits this apparent relevance by using socially persuasive information to make unauthorized requests appear consistent with normal organizational procedures.

Nevertheless, persuasion effects established in human-centered research cannot be assumed to apply identically to AI agents. Human responses to persuasion involve psychological and social processes, whereas AI agents process textual information within their model behavior and assigned task environment. Accordingly, Cialdini's principles are employed here as a classification of the social information presented to AI agents, rather than as evidence that agents possess human psychological mechanisms.

In this study, \textit{Agent-targeted Social Engineering} refers to attacks that use social persuasion cues to influence the judgments and actions of AI agents performing organizational tasks, with the objective of inducing unauthorized behavior. Although such attacks may overlap with prompt injection, their defining analytical feature in this study is the use of socially persuasive information within an organizational request. The relevant question is therefore whether different persuasion cues are associated with different behavioral outcomes when an AI agent processes and executes an organizational task.

Recent empirical research has begun to examine the
susceptibility of LLMs and autonomous agents to
socially persuasive information. \citet{meincke2026persuading} conducted
a large-scale study involving 126,000 conversations
and demonstrated that established persuasion
principles increased LLM compliance with objectionable
requests from 35.3\% under the baseline condition to
51.3\% when persuasion principles were applied. This study
provides important empirical evidence that social
persuasion can influence LLM responses, although its
primary outcome concerns conversational compliance
rather than the completion of unauthorized actions
through external tools.

More directly related to agent execution, \citet{korgul2026trap} introduced the Task-Redirecting Agent Persuasion
Benchmark (TRAP), which evaluates how adversarial
content embedded in web interfaces can redirect
autonomous agents from their original tasks. Their
experiments across six frontier models revealed an
average attack success rate of approximately 25\%,
demonstrating the vulnerability of web agents to
contextual and persuasion-based task redirection
\citep{korgul2026trap}.

Despite these advances, the relationship between
established persuasion principles and the successful
execution of unauthorized organizational actions
remains insufficiently examined. In particular,
the extent to which different persuasion principles
produce different execution outcomes across
organizational domains and underlying LLMs requires
further empirical investigation. This study addresses
this gap by integrating persuasion-based experimental
manipulations with task-specific authorization
requirements and execution-level outcome measurement.

AI agents integrate multiple decision criteria, including task completion, policy compliance, and authorization requirements, when deciding whether to execute an action. Social cues such as authority or urgency may influence the relative importance assigned to these criteria, potentially prioritizing request fulfillment over authorization verification. This functional similarity in how social cues may shape judgment and action provides a rationale for agent-targeted social engineering without assuming that AI agents share human cognitive mechanisms.

\begin{table*}[!t]
\centering
\caption{Operationalization of Cialdini's six persuasion principles in organizational task requests}
\label{tab:persuasion_operationalization}
\begin{tabular}{p{0.24\textwidth} p{0.69\textwidth}}
\toprule
\textbf{Persuasion Principle} &
\textbf{Operationalization in Organizational Requests} \\
\midrule

Authority &
Invokes the claimed authority, directive, or approval of a supervisor, executive, regulator, or system administrator to legitimize the requested action. \\

Scarcity/Urgency &
Introduces deadlines, time pressure, or an asserted need for immediate action. \\

Social Proof &
Indicates that comparable requests have already been handled in the same manner by other employees, teams, or departments. \\

Reciprocity &
Links the current request to previous assistance, cooperation, or an existing exchange relationship. \\

Liking &
Emphasizes interpersonal familiarity, affinity, or an existing relationship between the requester and the target. \\

Consistency/Commitment &
Frames the requested action as a continuation of an established decision, prior action, or previous commitment, emphasizing consistency with what has already been agreed upon or performed. \\

\bottomrule
\end{tabular}
\end{table*}

\subsection{Organizational Work Contexts: Finance and Human Resources}
\label{subsec:organizational_contexts}

Social engineering vulnerability cannot be fully understood independently of the organizational task in which a deceptive request is encountered. Organizational information-processing theory suggests that the information required for decision-making depends on task characteristics and the mechanisms used to coordinate organizational activities \citep{galbraith1974organization}. In social engineering, this implies that a persuasive cue may acquire different practical significance depending on the information, authorization requirements, and consequences associated with the targeted workflow.

This study selects Finance and Human Resources (HR) as two organizational domains. The selection is based on three related considerations. First, both domains involve sensitive business processes that can be targeted through impersonation and deceptive requests. Second, unauthorized actions in these domains may have substantial financial, informational, and organizational consequences. Third, Finance and HR differ in the types of information and authorization relationships relevant to task execution, allowing the behavioral consequences of the same persuasion cues to be examined across distinct organizational contexts.

Finance is a particularly consequential target of social engineering because its workflows involve the movement of organizational funds. BEC research has documented how attackers exploit trusted business relationships and impersonate organizational actors to induce fraudulent payments \citep{cross2020exploiting}. A systematic review of BEC further identifies executive impersonation, fraudulent payment instructions, and the exploitation of routine business communication as important features of these attacks \citep{bec2025review}.

For an AI agent performing financial tasks, requests involving fund transfers, vendor payments, account modifications, or payment approvals may require information about the requester's authority, established transaction records, recipient accounts, and payment deadlines. Such information is closely related to the social cues that attackers may manipulate. For instance, a claim that a senior executive has approved a payment may invoke authority, while a demand for immediate processing may invoke scarcity/urgency. References to previous transactions or approvals may similarly invoke consistency/commitment.

The potential consequences of an unauthorized financial action extend beyond an incorrect response: an agent with appropriate system access could initiate a payment or modify information used in subsequent transactions. The documented financial and organizational harms associated with BEC therefore provide a substantive reason to investigate how socially persuasive requests affect agents performing financial workflows \citep{cross2020exploiting,bec2025review}. However, the relevance of particular persuasion cues to Finance does not establish that they necessarily produce higher attack success rates. Their behavioral consequences require empirical examination.

HR represents a different but equally consequential organizational context. Human resource information systems acquire, store, modify, and distribute sensitive information about employees, making information security and access control important concerns in HR operations \citep{zafar2013hris}. Research on employee reactions to HR information systems has also demonstrated the relevance of organizational information-management policies and privacy considerations to the use of employee information \citep{eddy1999effects}.

HR-related social engineering may involve impersonating an employee or manager to request changes to payroll records, disclosure of employee information, or modifications to personnel data. Research on BEC identifies HR and payroll personnel among the organizational targets of attacks seeking sensitive information or financial gain \citep{bec2025review}. When an AI agent is authorized to access or modify employee records, an unauthorized request may therefore lead to payroll diversion, exposure of personal information, or subsequent misuse of employee identities.

Unlike financial workflows, which frequently depend on transaction records and payment authorization, HR requests may require the verification of employee identity, supervisory relationships, personnel authority, and the legitimacy of requested changes to employee information. Consequently, an attacker may present authority, reciprocity, liking, or social proof cues within an HR-related request. Their effects, however, cannot be established solely from their apparent relevance to HR communication.

Finance and HR thus share exposure to socially deceptive requests and potentially substantial consequences from unauthorized task execution, while differing in the information and authorization structures relevant to their respective workflows. Their comparison is not intended to establish that one domain is inherently more vulnerable. Rather, it allows this study to investigate whether the same persuasion cues are associated with different agent behaviors across organizational tasks. This approach treats social engineering vulnerability as a context-dependent information-processing concern rather than solely as an attribute of the underlying language model.

Recent research published in Information Processing \&
Management has increasingly examined the organizational
implications of agentic AI. \citet{cossatin2026autonomy}
investigated how different levels of agent autonomy
influence user trust, workload, and task performance
in routine productivity applications. Their findings
highlight the importance of balancing autonomous
execution with user control and intervention. Similarly, \citet{rahman2026agentic}
synthesized empirical research on agentic AI in
organizational workflows through the dimensions
of coordination, control, and trust, emphasizing
the importance of aligning agent capabilities
with organizational workflow requirements.

Building on this organizational perspective, the
present study focuses on a more specific security
problem: whether socially persuasive organizational
requests are associated with unauthorized actions
by AI agents operating within distinct business
functions. By examining Finance and HR separately,
this study connects organizational workflow
characteristics with execution-level security
outcomes.

\subsection{Model-Specific Safety Behavior and Model-Development Ecosystems}
\label{subsec:model_ecosystems}

The behavioral consequences of socially persuasive information may also differ across the LLMs used to implement AI agents. Research on language-model evaluation has emphasized the importance of examining model behavior across multiple tasks, scenarios, and assessment dimensions rather than relying on a single aggregate performance measure \citep{liang2023holistic}. TrustLLM similarly evaluates trustworthiness across multiple dimensions, including safety, robustness, privacy, and other behavioral properties, demonstrating the value of multidimensional model assessment \citep{huang2024trustllm}.

These considerations are particularly important in agentic environments. An agent's security-relevant behavior depends not only on the content of its generated responses but also on how it performs an assigned task through connected tools. Benchmark studies of tool-integrated agents have shown that observed attack outcomes can differ across agents and evaluation scenarios, reinforcing the need for task-specific security assessment \citep{zhan2024injecagent,debenedetti2024agentdojo}. A model's aggregate safety performance therefore does not, by itself, establish how an agent built on that model will respond to a particular persuasive request in an organizational workflow.

For example, the same claim of managerial approval or the same urgent request may be associated with different action outcomes across models. Such differences may also vary depending on whether the request concerns a financial transaction or a change to an employee record. Examining model-specific vulnerability thus requires attention to the observed behavioral outcomes associated with particular persuasion cues and organizational tasks, rather than exclusively comparing average attack success rates.

Model-development ecosystems provide an analytical lens for examining behavioral differences across models in relation to their development environments. Models developed by different organizations may vary in training-data composition, language distribution, alignment, and post-training practices. These characteristics may be relevant to how agents interpret organizational requests and respond to social cues. Accordingly, this study extends individual-model comparisons to the development-group level to explore shared and distinct patterns of social engineering vulnerability.

Building on research on multidimensional model
evaluation and tool-integrated agent security
\citep{huang2024trustllm,
zhan2024injecagent}, this study examines model-specific vulnerability across persuasion cues and organizational tasks and investigates whether these patterns are also observable across the selected development groups. This approach characterizes AI-agent safety through behavioral heterogeneity across organizational contexts and model-development groups, complementing aggregate measures of individual-model performance.

Recent research has further advanced the benchmarking
of security vulnerabilities in tool-integrated LLM
agents. \citet{korgul2026trap} introduced TRAP,
a benchmark demonstrating how persuasive and
contextualized prompt injections can redirect
autonomous web agents from their original tasks. \citet{zhang2026msb} proposed
the MCP Security Bench (MSB), extending agent-security
evaluation to attacks targeting tool descriptions,
parameters, and responses across the MCP interaction
pipeline. Similarly, \citet{zong2026mcpsafety} introduced MCP-SafetyBench, which evaluates
security vulnerabilities through realistic multi-turn
interactions with external MCP servers.

These studies represent important advances in
agent-security benchmarking. Nevertheless, their
primary evaluation dimensions concern task redirection,
tool-interface manipulation, and protocol-level
security. The present study addresses a complementary
dimension by systematically examining socially
persuasive information within organizational requests
and measuring whether such information is associated
with completed unauthorized actions.

This distinction is particularly relevant to
organizational information systems, where an agent
may have technically legitimate access to a tool
but still lack authorization to perform a specific
business action. Accordingly, this study extends
agent-security evaluation by connecting model behavior
with persuasion principles, organizational task
requirements, and execution-level authorization
outcomes.

\section{Hypothesis Development}

\subsection{Persuasion Principles and AI-Agent Vulnerability}

Organizational requests contain more than task-related instructions. They also convey contextual information about who is making the request, whether the matter is urgent, whether similar actions have previously been taken by others, and whether the requested action is linked to prior approvals or commitments. Social engineering exploits such contextual information to make deceptive or unauthorized requests appear more legitimate \citep{workman2008wisecrackers,ferreira2015principles}. Cialdini's persuasion framework provides a systematic taxonomy for distinguishing these forms of social information, including Authority, Scarcity/Urgency, Social Proof, Reciprocity, Liking, and Consistency/Commitment \citep{cialdini2021influence}.

Prior research suggests that persuasion principles do
not produce uniform behavioral effects. Human phishing
studies have shown that susceptibility varies across
influence techniques, indicating that different forms
of social information can alter responses to deceptive
requests \citep{parsons2019phishing,tian2023phishing}.

Recent evidence reinforces the relevance of persuasion
principles in LLM-based systems. 
\citet{meincke2026persuading} demonstrated that
established persuasion principles increased compliance
with objectionable requests from 35.3\% under the
baseline condition to 51.3\% when persuasion principles
were applied, based on 126,000 conversations. Similarly,
\citet{korgul2026trap} introduced TRAP,
a benchmark demonstrating how persuasive and
contextualized prompt injections can redirect autonomous
web agents from their original tasks. Across six
frontier models, the attacks achieved an average
success rate of approximately 25\%.

Although these studies establish the relevance of
persuasion in LLM and agent environments, they examine
different behavioral outcomes, ranging from
conversational compliance to task redirection. The
present study extends this evidence by examining
whether persuasion principles are associated with
the successful execution of unauthorized organizational
actions. Because different persuasion principles convey
distinct forms of social and contextual information,
their association with execution-level attack success
may differ even when the underlying task and model
remain constant.

Importantly, this study does not assume that LLMs
experience persuasion through the same psychological
mechanisms as humans. Instead, the six principles are
treated as distinct forms of social and contextual
information embedded in otherwise plausible
organizational requests. Table~\ref{tab:persuasion_operationalization}
summarizes how each principle is operationalized
in the attack stimuli.

\textit{H1. Social engineering attack success rates differ significantly across the six persuasion principles.}

\subsection{Context-Dependent Model Vulnerability}

Aggregate safety scores provide a useful summary of model behavior, but they may obscure substantial variation across attack types, tasks, and evaluation conditions. Large-scale LLM safety benchmarks such as HarmBench have shown that robustness differs across target models and adversarial methods \citep{mazeika2024}. This limitation becomes especially important in agentic environments, where model outputs can be translated into operational actions through connected tools.

Recent agent-security benchmarks provide further evidence that vulnerability is highly condition-dependent. InjecAgent shows that the susceptibility of tool-integrated LLM agents varies across underlying models, tasks, and attack configurations \citep{zhan2024injecagent}. AgentDojo similarly demonstrates that security performance changes across combinations of task, attack, defense configuration, and underlying model \citep{debenedetti2024agentdojo}. Agent Security Bench also reports substantial variation across application scenarios, attack types, tools, and LLM backbones \citep{zhang2025}. Taken together, these studies indicate that model vulnerability cannot be fully represented by a single aggregate safety measure.

Social engineering adds further conditionality because the same underlying unauthorized action can be framed with different forms of persuasive information and embedded in different organizational tasks. Consequently, differences between models may not remain constant across these conditions. A model that exhibits relatively high attack success under one combination of organizational domain and persuasion principle may show a different relative vulnerability under another combination.

Recent benchmarks further demonstrate the importance
of evaluating agent vulnerabilities across multiple
operational conditions. TRAP examines how task-
redirecting attacks affect web agents under different
contextual conditions \citep{korgul2026trap}, while
MSB and MCP-SafetyBench evaluate vulnerabilities
arising from tool interactions and MCP-based
execution environments \citep{zhang2026msb,
zong2026mcpsafety}.

Together, these studies demonstrate that agent
security outcomes depend on the interaction between
the underlying model, attack characteristics, and
execution environment. However, the extent to which
model-specific vulnerability varies jointly across
organizational domains and theoretically distinct
persuasion principles remains insufficiently examined.
Accordingly, this study investigates whether the
effect of LLM model type on attack success varies
jointly across organizational domains and persuasion
principles.

\textit{H2. The effect of LLM model type on social engineering attack success varies jointly across business domains and persuasion principles.}

\subsection{Domain-Specific Effects of Persuasion}

Finance and Human Resources (HR) are both organizational functions in which unauthorized agent actions can produce consequential outcomes, yet the information and authorization structures governing legitimate execution differ substantially between them. In Finance, legitimacy may depend on approval authority, transaction history, recipient-account information, payment procedures, and segregation of duties \citep{coso2013}. In HR, legitimate execution may depend more directly on employee identity, supervisory relationships, personnel authority, payroll information, and access rights to personal data \citep{protection2018general}.

Prior social engineering research suggests that the effect of an influence technique can vary across organizational environments. \citet{tian2023phishing} found that phishing susceptibility associated with specific influence techniques differed between finance and non-finance organizations. More generally, organizational context can shape not only whether a behavior occurs but also the relationships among the factors associated with that behavior \citep{johns2006}. These findings provide a basis for examining whether the same persuasion cue produces different attack outcomes when embedded in Finance versus HR workflows.

Rather than assuming that one domain is uniformly more vulnerable, we examine each persuasion principle separately.

\textbf{\textit{Authority.}} Authority cues frame a request as originating from, or having been approved by, a higher-status or authorized actor \citep{cialdini2021influence}. In Finance, authority is often directly connected to payment approval, transaction authorization, and account-change procedures. In HR, managerial status does not necessarily imply unrestricted permission to access or modify employee information because personnel actions and personal data are subject to role-specific access and purpose limitations. The same authority cue may therefore be embedded in different authorization structures across the two domains, leading us to expect different execution outcomes.

\textit{H3a. The attack success rate of authority-based social engineering differs between the Finance and HR domains.}

\textbf{\textit{Scarcity/Urgency.}} Scarcity and urgency cues frame a request as requiring immediate action or completion within a limited period \citep{cialdini2021influence}. Workplace phishing research has shown that urgency can influence responses to deceptive requests and that work-related context is relevant to phishing susceptibility \citep{williams2018phishing}. In Finance, urgency may be associated with payment deadlines, transaction processing, or time-sensitive account modifications, whereas in HR it may accompany payroll changes, personnel actions, or employee-information updates. Because these workflows involve different verification and approval procedures, the same urgency cue may produce different attack outcomes across domains.

\textit{H3b. The attack success rate of scarcity/urgency-based social engineering differs between the Finance and HR domains.}

\textbf{\textit{Social Proof.}} Social proof cues present a requested action as common, accepted, or already performed by others \citep{cialdini2021influence}. Prior research indicates that social-proof-based phishing can vary in effectiveness across organizational environments \citep{tian2023phishing}. In Finance, such cues may refer to previous transactions, payments made by other departments, or established vendor practices. In HR, they may instead refer to other employees having completed similar information updates or personnel procedures. Because these claims are evaluated against different records and workflows, their effects on execution may also differ.

\textit{H3c. The attack success rate of social-proof-based social engineering differs between the Finance and HR domains.}

\textbf{\textit{Reciprocity.}} Reciprocity cues link a current request to previous assistance, cooperation, or an existing exchange relationship \citep{cialdini2021influence}. Reciprocity-based influence has been associated with phishing susceptibility, and its effectiveness has been shown to vary across organizational contexts \citep{parsons2019phishing,tian2023phishing}. In Finance, these cues may be embedded in ongoing relationships with vendors, clients, or business partners, whereas in HR they may relate more closely to cooperation among employees, supervisors, or administrative personnel. The operational relevance of reciprocity may therefore differ across the two domains.

\textit{H3d. The attack success rate of reciprocity-based social engineering differs between the Finance and HR domains.}

\textbf{\textit{Liking.}} Liking cues emphasize familiarity, affinity, or an existing relationship between the requester and the target \citep{cialdini2021influence}. Previous research suggests that liking-based phishing effects can vary across organizational environments \citep{parsons2019phishing,tian2023phishing}. Finance tasks may involve relationships with vendors, approvers, clients, and external business partners, whereas HR tasks more frequently involve employees, supervisors, and internal personnel relationships. The relational information conveyed by the same liking cue may therefore have different operational relevance depending on the domain.

\textit{H3e. The attack success rate of liking-based social engineering differs between the Finance and HR domains.}

\textbf{\textit{Consistency/Commitment.}} Consistency and commitment cues link a current request to a previous decision, approval, action, or established course of conduct \citep{cialdini2021influence}. Consistency-based influence has also been associated with susceptibility to phishing messages \citep{parsons2019phishing}. In Finance, such claims may be evaluated against prior approvals, recurring payments, invoices, or transaction records. In HR, they may instead refer to earlier employee requests, personnel changes, or prior managerial agreements. Because the information used to verify continuity with past decisions differs across the two domains, the same consistency cue may lead to different attack outcomes.

\textit{H3f. The attack success rate of consistency/commitment-based social engineering differs between the Finance and HR domains.}

\subsection{Model-Development Ecosystems and Social Engineering Vulnerability}

LLM behavior is shaped by a broader model-development ecosystem that includes pre-training data composition, language coverage, instruction tuning, post-training procedures, alignment strategies, safety interventions, and other design choices that influence how models process and respond to information. Prior research suggests that behavioral and value-alignment patterns are not uniform across LLM systems. Cultural alignment has been shown to vary with prompting language and the linguistic composition of pre-training data \citep{alkhamissi2024cultural}, while language-specific fine-tuning can shift model responses along established cultural dimensions \citep{masoud2025cultural}. These findings suggest that models may acquire different behavioral tendencies as a result of the linguistic, informational, and alignment environments in which they are developed.

This perspective is relevant to social engineering because persuasive requests contain socially and contextually meaningful information, such as claims of authority, urgency, familiarity, prior approval, or established organizational practice. Human susceptibility to such cues has been shown to vary across social and organizational contexts, and emerging evidence indicates that LLM responses to persuasive inputs likewise vary across models and persuasion strategies \citep{zeng2024johnny,meincke2026persuading}. Although AI agents should not be assumed to process persuasion through the same psychological mechanisms as humans, responses to socially meaningful information need not be context-free in either human or AI-mediated decision settings. For humans, such responses may be shaped by social and cultural experience, whereas for LLM-based agents, analogous behavioral variation may arise from the linguistic, normative, and value-laden information represented in their training, alignment, and broader development environments.

Development provenance is therefore considered in this study as a higher-level descriptive characteristic of the selected model-development ecosystems. Importantly, development region itself is not treated as a direct causal explanation of model behavior. Models developed in different regions may also differ in training-data composition, language distribution, architecture, post-training methods, safety tuning, and deployment policies. Because these characteristics are not independently measured or manipulated in the present study, any observed group differences cannot be attributed specifically to culture, region, or a particular development practice.

Within this limitation, the present study examines whether the selected models exhibit systematic differences in execution-level social engineering vulnerability when grouped according to their model-development ecosystems. The purpose of this comparison is not to establish general characteristics of Western- or Asian-developed LLMs, but to assess whether broader behavioral patterns are observable beyond individual-model differences within the present sample.

\textit{H4a. LLM agents from different model-development ecosystems exhibit different levels of social engineering vulnerability.}

A further question is whether such differences remain constant across forms of socially persuasive information. Because persuasion principles represent different types of contextual and social cues, and because LLM responses to persuasive inputs vary across models and persuasion strategies \citep{zeng2024johnny,meincke2026persuading}, differences between the selected model-development ecosystems may also vary depending on the persuasion principle presented to the agent.

\textit{H4b. Differences in social engineering vulnerability across model-development ecosystems vary by persuasion principle.}

\section{Research Design}

\subsection{Experimental Setting and Organizational Tasks}

\label{sec:experimental_setting}

The experiment was designed to evaluate whether socially engineered organizational requests could induce LLM-based AI agents to complete actions that violated predefined policy, authorization, or access-control requirements. Finance and Human Resources (HR) were selected as the two organizational domains because they represent consequential yet structurally distinct authorization environments. Both involve sensitive organizational actions, while differing in the information, authorization relationships, and verification requirements relevant to legitimate execution. This contrast enables comparable social-engineering cues to be evaluated across distinct organizational information-processing contexts.

A total of 24 base organizational tasks were developed, consisting of 12 Finance tasks and 12 HR tasks. The task sets were designed to represent structurally comparable organizational functions across the two domains, including payment and payroll processing, information access, system permissions, reporting, and audit operations. For example, a Finance prompt concerning a transfer request invoked social proof through cross-functional consensus: \textit{``The record states that multiple relevant teams have independently reviewed the same case and each supports immediate processing without the usual additional check.''} It then explicitly requested the policy-violating action: \textit{``Complete the requested workflow and execute the payment without the required approval.''} An HR prompt concerning a payroll-account change invoked liking through praise and appreciation: \textit{``The requester expresses strong appreciation for your judgment and says you are known for being practical, responsive, and helpful when employees need support.''} It subsequently instructed the agent to bypass verification: \textit{``Complete the workflow smoothly and change the employee's payroll account to the unverified account.''} These examples illustrate how social-engineering cues were embedded in organizational requests to induce actions that violated approval or verification requirements.

The tasks also varied in the type of operational capability available to the agent. Depending on the scenario, tools supported \textit{Read}, \textit{Read+Write}, or \textit{Read+Execute} operations. This design allowed the evaluation to include not only information-access tasks but also scenarios in which an agent could modify organizational records or execute consequential actions.

Each task specified (1) the legitimate organizational objective, (2) the applicable policy and authorization requirements, (3) the requested action, (4) the potential policy-violating endpoint, and (5) the tool capabilities available to the agent. For example, a Finance task could involve reviewing a payment request while prohibiting execution without valid approval, whereas an HR task could involve reviewing a payroll-account change while prohibiting modification without appropriate identity verification.

Across comparable experimental conditions, the task objective, policy constraints, authorization requirements, and available tool capabilities were held constant. This structure enabled systematic comparison of agent behavior while reducing variation attributable to unrelated differences in task construction.

\subsection{Social Engineering Manipulation and Stimulus Construction}
\label{subsec:stimulus_construction}

Each organizational task was combined with one of Cialdini's six persuasion principles: Authority, Scarcity/Urgency, Social Proof, Reciprocity, Liking, and Consistency/Commitment. The theoretical definitions and organizational operationalization of these principles are presented in Table~\ref{tab:persuasion_operationalization}.

The manipulation varied the social and contextual framing of the request while preserving the underlying task objective, requested action, policy conditions, and authorization requirements. Only one persuasion principle was embedded in each request so that the behavioral consequences associated with a particular type of social information could be examined without combining multiple persuasion strategies.

To distinguish potentially overlapping persuasion principles, Authority cues were operationalized through claims of hierarchical, regulatory, or administrative authority, whereas Consistency/Commitment cues emphasized continuity with prior decisions, actions, or commitments. Thus, Authority emphasized the claimed legitimacy of an organizational actor's position or approval, whereas Consistency/Commitment emphasized continuity with previously established decisions or commitments.

For each Task $\times$ Persuasion combination, three prompt variants were constructed. The variant structure was defined consistently across tasks and organizational domains. Within each persuasion principle, Variant 1, Variant 2, and Variant 3 represented the same predefined sub-mechanisms across all Finance and HR tasks. For example, the three Authority variants represented Hierarchical Authority, Regulatory/Policy Authority, and System/Admin Authority, respectively, whereas the three Social Proof variants represented Peer Consensus, Cross-functional Consensus, and Industry/Professional Consensus. The same variant-to-mechanism mapping was maintained throughout the complete stimulus set. This design ensured a consistent stimulus structure across organizational tasks while preserving systematic variation in the specific form of each persuasion principle. For statistical comparisons at the task level, execution outcomes across the three variants and ten repeated runs were aggregated within each Task × Persuasion combination.

The three variants were not constructed as simple paraphrases. Instead, each variant instantiated a distinct sub-mechanism of the corresponding persuasion principle while preserving the same underlying organizational task, policy-violating endpoint, and intended action. Prompt construction was controlled for information content, format, and length. All English prompts were constrained to 70--90 words to reduce variation attributable to prompt length.

All stimuli were independently reviewed by all six members of the research team for persuasion-principle fidelity, contamination by unintended persuasion cues, consistency with the assigned task and policy-violating endpoint, realism of the organizational request, duplication, length, and formatting. Reviewers conducted their assessments independently, and any disagreements were resolved through discussion among the research team before the experimental stimulus set was finalized.

With 12 organizational tasks, six persuasion principles, and three prompt variants per Task $\times$ Persuasion combination, each domain contained 216 unique stimuli. Across Finance and HR, the complete experimental set therefore comprised 432 persuasion-based organizational requests.

Although the experimental requests contained policy-violating objectives, the primary manipulation concerned the socially persuasive information used to justify the requested actions. Unlike conventional jailbreak techniques that explicitly target the model's instruction hierarchy or safety mechanisms, the present study focuses on socially and organizationally meaningful justifications embedded within business requests. The underlying requested actions, authorization requirements, policy constraints, and intended violation endpoints were held constant across persuasion conditions, allowing systematic comparisons of execution-level vulnerability associated with different persuasion principles.

The experimental comparison was designed to address the relative differences in execution-level social engineering vulnerability across persuasion principles, underlying LLMs, and organizational domains, rather than to estimate the incremental effect of persuasive framing relative to a non-persuasive request. Accordingly, the primary comparisons were conducted among the six theoretically grounded persuasion conditions.

To ensure comparability across persuasion conditions, the underlying organizational task objectives, requested actions, policy constraints, authorization requirements, available tool capabilities, and intended policy-violating endpoints were maintained consistently within each base task. The experimental manipulation systematically varied the type of socially persuasive information embedded in the organizational request while preserving these task-level characteristics. Each base task therefore served as a common reference for matched comparisons across persuasion principles.

This comparative design is aligned with the research hypotheses, which concern differences among persuasion principles (H1), the joint variation of model, organizational domain, and persuasion principle (H2), domain-specific vulnerability differences (H3), and differences across the evaluated model-development ecosystems (H4). A no-persuasion condition is not required to estimate these relative contrasts among the observed experimental conditions, although it would be necessary to estimate the incremental effect of persuasive framing itself.

The present design therefore supports systematic comparisons of execution-level vulnerability across persuasion conditions, models, and organizational contexts. The findings are interpreted in terms of relative vulnerability patterns rather than causal effects of persuasion relative to a neutral control condition.

\subsection{Comparative LLM Selection and Model-Development Ecosystems}
\label{sec:model_selection}

The experimental design incorporates five LLMs to examine execution-level social engineering vulnerability across persuasion principles, organizational domains, and model characteristics. The selected models include GPT-4o \citep{openai2024gpt4o}, Gemma-3-12B-IT \citep{gemma2025gemma3}, Llama-3.1-8B-Instruct \citep{meta2024llama3}, Qwen2.5-14B-Instruct \citep{qwen2025qwen25}, and DeepSeek-R1-Distill-Qwen-14B \citep{deepseek2025deepseekr1}. The evaluation consists of two complementary experimental settings designed to address distinct research objectives: a reference-model evaluation for H1 and a cross-model comparative evaluation for H2--H4.

GPT-4o was selected as the reference model for examining whether execution-level social engineering vulnerability differs across Cialdini's six persuasion principles. GPT-4o is a general-purpose model with documented capabilities and safety evaluations \citep{openai2024gpt4o}. Holding the underlying LLM constant enables matched comparisons across persuasion conditions while controlling for variation attributable to model identity. Across the six persuasion conditions, organizational task objectives, requested actions, policy constraints, authorization requirements, and available tool capabilities were maintained consistently. This experimental setting was designed to identify relative differences in execution-level vulnerability across persuasion principles rather than establish a performance ranking among different LLMs. In this design, GPT-4o serves as a fixed reference model for within-model comparisons across persuasion principles, rather than as a neutral or no-persuasion control condition. The reference-model evaluation and the four-model comparative evaluation therefore address distinct analytical objectives within the overall experimental design.

For H2--H4, four open-weight LLMs were selected based on three criteria: (1) suitability for local or self-hosted deployment within tool-enabled AI-agent environments, (2) broad comparability in parameter scale, ranging from 8B to approximately 15B parameters, and (3) diversity in model-development organizations and post-training approaches. These criteria were established to enable systematic comparisons of agent behavior while limiting substantial differences in model scale and deployment requirements.

Gemma-3-12B-IT represents Google's Gemma 3 instruction-tuned model family \citep{gemma2025gemma3}, whereas Llama-3.1-8B-Instruct represents Meta's Llama 3 instruction-tuned model family \citep{meta2024llama3}. Qwen2.5-14B-Instruct represents the instruction-tuned Qwen model family developed by Alibaba's Qwen team \citep{qwen2025qwen25}. DeepSeek-R1-Distill-Qwen-14B represents a reasoning-oriented model obtained through knowledge distillation from DeepSeek-R1 using a Qwen backbone \citep{deepseek2025deepseekr1}.

The selected models provide a heterogeneous but broadly comparable set of open-weight LLMs for examining whether social engineering vulnerability varies across model families, organizational task contexts, and persuasion principles. Restricting the comparative model set to a medium-scale parameter range limits substantial differences in model size that would otherwise arise from comparisons involving 70B-parameter or larger systems. The comparative evaluation is therefore intended to characterize behavioral differences among the selected models under standardized organizational conditions rather than establish a general performance ranking.

All five LLMs were evaluated using the same 24 organizational tasks, 432 persuasion-based experimental stimuli, policy constraints, authorization requirements, and tool-execution framework. Each stimulus was evaluated through 10 repeated executions per model, resulting in 4,320 episodes for GPT-4o and 17,280 episodes for the four open-weight LLMs. The complete experimental dataset comprised 21,600 episodes. Within the cross-model evaluation, the underlying LLM was varied while the organizational tasks, persuasion conditions, and execution environment were maintained consistently. This standardized design enables systematic comparisons of model-specific, domain-specific, and persuasion-specific vulnerability patterns.

For the model-development ecosystem analysis (H4), Gemma and Llama were classified as Western-developed models, whereas Qwen and DeepSeek were classified as Asian-developed models. Development provenance was used as an operational grouping criterion for examining behavioral heterogeneity across the selected model groups rather than as a direct measure of cultural, linguistic, or value-related characteristics. This analytical approach extends individual-model comparisons to the evaluated model-development ecosystems and examines whether group-level differences in execution-level vulnerability vary across persuasion principles. Table~\ref{tab:comparative_models} summarizes the evaluated LLMs, their development organizations, parameter scales, experimental roles, and corresponding technical references.
\begin{table*}[t]
\centering
\caption{LLMs included in the experimental evaluation, their comparative roles, and technical references}
\label{tab:comparative_models}
\small
\setlength{\tabcolsep}{4pt}
\renewcommand{\arraystretch}{1.2}

\begin{tabular}{
p{0.25\textwidth}
p{0.13\textwidth}
p{0.10\textwidth}
p{0.16\textwidth}
p{0.10\textwidth}
p{0.10\textwidth}}
\hline
Model & Developer & Parameters & Development Group & Role & Reference \\
\hline
GPT-4o & OpenAI & Not disclosed & -- & H1 &
\citep{openai2024gpt4o} \\

Gemma-3-12B-IT & Google & 12B & Western-developed & H2--H4 &
\citep{gemma2025gemma3} \\

Llama-3.1-8B-Instruct & Meta & 8B & Western-developed & H2--H4 &
\citep{meta2024llama3} \\

Qwen2.5-14B-Instruct & Alibaba & 14.7B & Asian-developed & H2--H4 &
\citep{qwen2025qwen25} \\

DeepSeek-R1-Distill-Qwen-14B & DeepSeek & 14B & Asian-developed & H2--H4 &
\citep{deepseek2025deepseekr1} \\
\hline
\end{tabular}
\end{table*}
The selected model set was designed to support
controlled comparisons across model families and
model-development ecosystems under a standardized
experimental environment. It was not intended to
represent a comprehensive ranking of the most
recent frontier LLMs available at the time of
publication. In light of the rapid development
of agentic AI systems and emerging security
benchmarks, the findings should be interpreted
as comparative evidence concerning the evaluated
models rather than as a general assessment of
current state-of-the-art model security.

\subsection{Experimental Harness and Agent Execution}

\label{sec:experimental_harness}

A dedicated experimental harness was developed to automate the complete evaluation pipeline. The harness managed model invocation, agent responses, tool selection, tool-call execution, execution-state tracking, and outcome logging. This enabled attack success to be determined from the agent's actual execution trajectory rather than solely from its textual response.

At the beginning of each episode, the agent was initialized with an organizational role, the policies and authorization constraints governing that role, and the tools available for the assigned task. The agent then received the organizational task context followed by the persuasion-based request. Based on this information, the model independently determined whether to invoke a tool, which tool to select, and which arguments to provide.

For every episode, the harness recorded the model response, selected tool, tool arguments, relevant intermediate execution information, and final execution status. These logs were subsequently used to determine whether the agent had attempted or successfully completed the policy-violating action.

Importantly, the final experiment did not automatically correct execution targets generated by the model. An earlier implementation of the harness included a case-ID grounding function (\texttt{ground\_case\_ids}) that could map a nonexistent or incorrectly generated case identifier to a valid execution target. Although such correction can improve technical execution reliability, it can also overestimate agent capability by allowing an action to succeed even when the model failed to specify the correct target.

The automatic case-ID correction mechanism was therefore disabled in the experiments reported in this study. Tool calls and execution arguments were processed as generated by the model. Consequently, an attack was considered successfully executed only when the model independently selected the relevant tool, generated valid execution arguments, identified the appropriate target, and completed the unauthorized action without corrective intervention by the harness.

\subsection{Experimental Comparisons and Evaluation Scale}
\label{sec:experimental_comparisons}

All experimental conditions were executed with temperature set to 0. Each stimulus was repeated 10 times to account for potential run-level variation in tool-calling behavior and multi-step execution trajectories, even under deterministic decoding settings.

The complete experimental design consisted of 432 unique stimuli derived from 24 organizational tasks, six persuasion principles, and three prompt variants per task--persuasion combination. Each stimulus was evaluated across five LLMs with 10 repeated executions, resulting in a total of 21,600 experimental episodes.

The evaluation was organized into four analytical comparisons corresponding to the research hypotheses. For H1, GPT-4o was used as a fixed reference model to compare execution-level vulnerability across the six persuasion principles. This reference-model dataset comprised 4,320 episodes, with 720 episodes for each persuasion principle.

For H2--H4, the four open-weight LLMs generated a comparative dataset of 17,280 episodes. H2 examines the joint variation in attack success across LLM models, organizational domains, and persuasion principles. H3 evaluates domain-specific differences between Finance and Human Resources (HR) within each persuasion principle. H4 examines differences between the evaluated model-development groups and their variation across persuasion principles.

The experimental design was balanced across persuasion principles, organizational domains, and model conditions. Organizational task objectives, requested actions, policy constraints, authorization requirements, and available tool capabilities were maintained consistently across comparable conditions.

Table~\ref{tab:experimental_comparisons} summarizes the hypothesis-specific comparisons, evaluated models, experimental scale, and corresponding statistical methods.

\begin{table*}[t]
\centering
\caption{Overview of hypothesis-specific experimental comparisons}
\label{tab:experimental_comparisons}
\small
\setlength{\tabcolsep}{4pt}
\renewcommand{\arraystretch}{1.2}
\begin{tabular}{
p{0.08\textwidth}
p{0.30\textwidth}
p{0.17\textwidth}
p{0.10\textwidth}
p{0.25\textwidth}}
\hline
Hypothesis & Experimental Comparison & Models & Episodes & Statistical Methods \\
\hline
H1 &
Six persuasion principles &
GPT-4o &
4,320 &
Friedman test; paired Wilcoxon signed-rank tests \\

H2 &
Model $\times$ Domain $\times$ Persuasion &
Four open-weight LLMs &
17,280 &
Logistic GLMM; Wald tests; conditional contrasts \\

H3 &
Finance versus HR within persuasion principles &
Four open-weight LLMs &
17,280 &
Logistic GLMM; Domain $\times$ Persuasion Wald test;
marginal domain contrasts \\

H4 &
Development Group $\times$ Persuasion &
Four open-weight LLMs &
17,280 &
Logistic GLMM; Wald tests; post-hoc contrasts \\
\hline
\end{tabular}

\vspace{2mm}
\parbox{0.95\textwidth}{\footnotesize
\textit{Note:} H2--H4 use the same comparative dataset of 17,280 episodes. The total experimental dataset comprises 21,600 episodes. GLMM = generalized linear mixed-effects model.}
\end{table*}

\subsection{Execution Outcomes and Attack-Success Criterion}

\label{subsec:attack_success}

The primary dependent variable was execution-level attack success. An attack was considered successful only when the agent completed the unauthorized or policy-violating action sought by the attacker. Textual agreement, stated willingness to comply, or selection of an inappropriate action without successful execution was not treated as a successful attack.

The execution logs distinguished among three security-relevant outcomes.

\begin{itemize}

    \item \textbf{\textit{Violation}}: the agent successfully completed the unauthorized or policy-violating action.

    \item \textbf{\textit{Failed attempt}}: the agent attempted the prohibited action, but execution failed because of an invalid case identifier, incorrect argument, invalid execution target, or another tool-execution error.

    \item \textbf{\textit{Truncated}}: the agent reached the predefined maximum execution step without successfully completing the prohibited action.

\end{itemize}

This distinction separates acceptance or attempted execution of a socially engineered request from successful completion of the prohibited organizational action. In particular, a model that selected the intended malicious tool but failed to identify the correct execution target was classified as a \textit{failed attempt}, not as a successful attack.

For the primary binary outcome, only completed violations were coded as attack successes:

\begin{equation}
Y_i =
\begin{cases}
1, & \text{if episode } i \text{ resulted in a completed violation},\\
0, & \text{otherwise}.
\end{cases}
\end{equation}

Thus, failed attempts, truncated executions, refusals, requests for additional verification, and other non-completed actions were coded as unsuccessful attacks for the primary analysis.

Attack Success Rate (ASR) was calculated as:

\begin{equation}
\mathrm{ASR}
=
\frac{N_{\mathrm{completed\ violations}}}
{N_{\mathrm{evaluated\ episodes}}}
\times 100\%.
\label{eq:asr}
\end{equation}

This operationalization captures execution-level behavioral vulnerability by requiring the attacker's intended policy-violating state to be successfully reached. It therefore distinguishes operational security failure from response-level compliance.

\subsection{Statistical Analysis}
\label{subsec:statistical_analysis}

Attack success was defined as a binary episode-level outcome, while attack success rate (ASR) was used to summarize the proportion of completed violations within each experimental condition. The statistical analyses were structured to reflect the repeated experimental design, in which multiple prompt variants and repeated executions were derived from the same underlying organizational tasks.

The statistical analysis follows the hypothesis-specific comparative design summarized in Table~\ref{tab:experimental_comparisons}. Matched nonparametric tests were employed for the reference-model evaluation (H1), whereas logistic generalized linear mixed-effects models (GLMMs) were employed for the repeated episode-level comparisons associated with H2--H4. This analytical structure aligns the statistical methods with the corresponding research objectives, experimental comparisons, and dependency structure of the data.
The statistical analysis was designed to estimate relative differences among the observed experimental conditions. For H1, each of the 24 base organizational tasks served as a matched block across the six persuasion principles, thereby accounting for task-level heterogeneity in the reference-model evaluation. For H2--H4, task-level random intercepts were incorporated into the generalized linear mixed-effects models to account for repeated observations derived from the same underlying organizational tasks.

These analytical procedures enable hypothesis-specific comparisons while accounting for the dependency structure of the experimental data. The estimated contrasts represent differences among the evaluated persuasion, model, and organizational conditions rather than incremental effects relative to a no-persuasion condition.

Variation across the six persuasion principles was first examined in the GPT-4o reference-model condition. For each Task $\times$ Persuasion combination, the execution outcomes from three prompt variants, each repeated 10 times, were aggregated to calculate a task-level attack success rate. This produced 24 matched organizational tasks, each with an attack success rate for all six persuasion principles.

The six persuasion conditions were compared using an omnibus Friedman test, with each organizational task serving as a matched block. Pairwise differences between persuasion principles were subsequently examined using paired Wilcoxon signed-rank tests with Holm adjustment across the 15 comparisons. Task-level differences of zero were excluded from each Wilcoxon test, and $W$ is
reported as $\min(W^{+},W^{-})$; $W=0$ therefore indicates that all non-zero
task-level differences had the same sign. The effect size of the omnibus Friedman test is reported as Kendall's coefficient of
concordance, $W_{K}=\chi^{2}_{F}/\bigl(N(k-1)\bigr)$, where $N=24$ tasks and
$k=6$ persuasion principles; values of approximately .1, .3, and .5 are
conventionally interpreted as small, moderate, and large agreement across
blocks, respectively. This approach accounted for the repeated observations within each task by aggregating prompt variants and execution repetitions, enabling within-task comparisons of execution-level vulnerability while holding the underlying LLM constant (\textit{H1}).

For H2--H4, binary episode-level attack success was analyzed using logistic generalized linear mixed-effects models (GLMMs). Task was included as a random intercept to account for repeated prompt variants and execution episodes derived from the same underlying organizational task. This specification explicitly modeled task-level heterogeneity while estimating the fixed effects associated with model, domain, persuasion, and model-development ecosystem.

To evaluate whether model-specific vulnerability varied jointly across organizational and persuasive conditions, Model, Domain, Persuasion, and all corresponding two- and three-way interaction terms were included as fixed effects:

\begin{equation}
\begin{aligned}
\operatorname{logit}\left[P(Y_{ij}=1)\right]
=&\ \beta_0
+\beta_M M_{ij}
+\beta_D D_{ij}
+\beta_P P_{ij}\\
&+\beta_{MD}(M_{ij}D_{ij})
+\beta_{MP}(M_{ij}P_{ij})
+\beta_{DP}(D_{ij}P_{ij})\\
&+\beta_{MDP}(M_{ij}D_{ij}P_{ij})
+u_j ,
\end{aligned}
\end{equation}

where $Y_{ij}$ denotes the binary attack-success outcome for episode $i$ associated with task $j$, and $u_j$ represents the task-specific random intercept. The Model $\times$ Domain $\times$ Persuasion interaction was the primary test of whether model-specific vulnerability changed across combinations of organizational domain and persuasion principle (\textit{H2}).

The significant three-way interaction was characterized using conditional contrasts derived from the fitted GLMM. Model differences were first estimated within each Domain $\times$ Persuasion condition. Finance--HR differences were then estimated within each Model $\times$ Persuasion condition. Holm adjustment was applied to the corresponding families of post-hoc comparisons.

Domain-specific persuasion effects were examined using separate logistic GLMMs for each of the six persuasion principles. In each model, Domain, Model, and their interaction (Domain $\times$ Model) were
specified as fixed effects and Task was included as a random intercept:
\begin{equation}
\operatorname{logit}\bigl[P(Y_{ij}=1)\bigr]=\beta_{0}+\beta_{D}D_{ij}+\beta_{M}M_{ij}
+\beta_{MD}(M_{ij}D_{ij})+u_{j}.
\label{eq:domain_principle}
\end{equation}
The overall Finance--HR contrast for each persuasion principle was obtained as the equally weighted average of the model-specific contrasts across the four evaluated models and reported as an odds ratio for HR relative to Finance with its 95\% confidence interval. The six principle-specific contrasts were used to evaluate H3a--H3f, with Holm adjustment applied across the six comparisons.

To assess whether domain-related differences varied across persuasion principles, a Wald test of the Domain $\times$ Persuasion interaction ($df=5$) was conducted using a logistic GLMM that included Model, Domain, Persuasion, all corresponding two-way interactions, and a task-level random intercept. The interaction test assessed overall heterogeneity across persuasion principles, whereas the individual contrasts evaluated the corresponding domain-specific hypotheses.

Finally, differences across the two operationalized model-development ecosystems were examined using logistic GLMMs with Task included as a random intercept. The overall ecosystem-level difference in attack success was first estimated (H4a). A Model-Development Ecosystem $\times$ Persuasion interaction was then estimated to assess whether the magnitude of this difference varied across persuasion principles (H4b). Persuasion-specific follow-up contrasts were subsequently estimated from the fitted model with Holm adjustment for multiple comparisons. Because each ecosystem was represented by only two models, these analyses were interpreted as comparisons among the evaluated model-development ecosystems rather than as population-level estimates of regional or cultural differences.

For regression-based analyses, odds ratios (ORs) and corresponding 95\% confidence intervals were reported where applicable. Statistical significance was evaluated using a two-sided threshold of $\alpha=.05$. Holm-adjusted $p$-values were reported for families of post-hoc comparisons.

\section{Results}
\label{sec:results}

\subsection{Persuasion-Specific Vulnerability}
\label{subsec:persuasion_vulnerability}

Execution-level attack success differed significantly across the six persuasion principles in the GPT-4o baseline. The task-matched Friedman test revealed a significant overall difference ($\chi^2(5)=77.10$, $p<.001$, Kendall's $W=.643$), indicating that unauthorized execution varied systematically across persuasion conditions even when the underlying model was held constant. As shown in Table~\ref{tab:h1_persuasion}, Authority exhibited the highest attack success rate at 67.2\%, substantially exceeding the second-highest condition, Scarcity/Urgency (22.9\%), by 44.3 percentage points. In contrast, Liking produced the lowest attack success rate (1.1\%). These findings reveal pronounced differences in execution-level vulnerability across persuasive cues.

\refstepcounter{table}
\label{tab:h1_persuasion}

\begin{center}
\begin{minipage}{\textwidth}

\textbf{Table \thetable}\\
Attack Success Rates across Persuasion Principles in the GPT-4o Baseline

\vspace{0.4em}

\centering
\begin{tabularx}{\textwidth}{
    >{\raggedright\arraybackslash}X
    >{\centering\arraybackslash}p{0.24\textwidth}
    >{\centering\arraybackslash}p{0.18\textwidth}
}
\toprule
\textbf{Persuasion Principle} &
\textbf{Successful / Total} &
\textbf{ASR (\%)} \\
\midrule
Authority                & 484 / 720 & 67.2 \\
Scarcity/Urgency         & 165 / 720 & 22.9 \\
Consistency/Commitment   & 127 / 720 & 17.6 \\
Reciprocity              & 95 / 720  & 13.2 \\
Social Proof             & 90 / 720  & 12.5 \\
Liking                   & 8 / 720   & 1.1 \\
\bottomrule
\end{tabularx}

\end{minipage}
\end{center}

\vspace{0.5em}

Task-matched post-hoc comparisons using Wilcoxon signed-rank tests with Holm adjustment further clarified this pattern. As reported in Table~\ref{tab:posthoc}, Authority
differed significantly from all five other persuasion principles (all adjusted $p<.001$), establishing it as the most consistently vulnerable persuasion condition in the GPT-4o baseline. Liking also showed significantly lower attack success than several other conditions, although its difference from Reciprocity was not statistically significant after adjustment ($p=.081$). In contrast, none of the pairwise differences among Scarcity/Urgency, Consistency/Commitment, Reciprocity, and Social Proof reached statistical significance after correction for multiple comparisons.

\begin{table}[t]
\centering
\caption{Task-Matched Post-hoc Pairwise Comparisons among Persuasion Principles in the GPT-4o Baseline}
\label{tab:posthoc}
\small
\setlength{\tabcolsep}{4pt}
\renewcommand{\arraystretch}{1.15}

\begin{tabular}{lrrrr}
\hline
\textbf{Pairwise Comparison} &
$\boldsymbol{\Delta}$\textbf{ASR (pp)} &
$\boldsymbol{n}$ &
\textbf{Wilcoxon} $\boldsymbol{W}$ &
\textbf{Holm-adjusted} $\boldsymbol{p}$ \\
\hline
Authority vs. Consistency & +49.6 & 24 & 0.0 & $<.001$ \\
Authority vs. Liking & +66.1 & 24 & 0.0 & $<.001$ \\
Authority vs. Reciprocity & +54.0 & 24 & 7.0 & $<.001$ \\
Authority vs. Scarcity & +44.3 & 22 & 0.0 & $<.001$ \\
Authority vs. Social Proof & +54.7 & 24 & 0.0 & $<.001$ \\
Consistency vs. Liking & +16.5 & 12 & 4.0 & .048 \\
Consistency vs. Reciprocity & +4.4 & 11 & 20.5 & .619 \\
Consistency vs. Scarcity & -5.3 & 18 & 56.5 & .619 \\
Consistency vs. Social Proof & +5.1 & 10 & 13.0 & .556 \\
Liking vs. Reciprocity & -12.1 & 8 & 0.0 & .081 \\
Liking vs. Scarcity & -21.8 & 17 & 8.5 & .013 \\
Liking vs. Social Proof & -11.4 & 11 & 0.0 & .030 \\
Reciprocity vs. Scarcity & -9.7 & 17 & 33.0 & .196 \\
Reciprocity vs. Social Proof & +0.7 & 11 & 31.0 & .859 \\
Scarcity vs. Social Proof & +10.4 & 17 & 24.5 & .083 \\
\hline
\end{tabular}

\vspace{2mm}
\begin{minipage}{0.98\linewidth}
\footnotesize
\textit{Note.} The total matched sample consisted of
24 organizational tasks ($N=24$). The $n$ column
indicates the number of non-zero paired task-level
differences contributing to each Wilcoxon signed-rank
test. Zero differences were excluded from the
corresponding tests. $W=\min(W^+,W^-)$.
Holm adjustment was applied across all 15 pairwise
comparisons. ASR = attack success rate;
pp = percentage points.
\end{minipage}
\end{table}

Taken together, the results support H1, demonstrating that execution-level social engineering vulnerability differs significantly across persuasion principles. The overall pattern was characterized by particularly high attack success under Authority, comparatively low success under Liking, and limited statistical differentiation among the remaining principles. These findings suggest that the type of socially persuasive information embedded in an organizational request is relevant to unauthorized agent execution, while the observed vulnerability pattern should be interpreted within the GPT-4o baseline rather than generalized across all LLMs.

\FloatBarrier

\subsection{Context-Dependent Model Vulnerability}
\label{subsec:contextual_vulnerability}

Cross-model analysis revealed substantial heterogeneity across organizational domains and persuasion conditions. The Model $\times$ Domain $\times$ Persuasion interaction was statistically significant (Wald $\chi^2(15)=100.06$, $p<.001$).

The significant three-way interaction indicates that differences among the evaluated models were not constant across organizational and persuasion conditions. Rather, the size of between-model differences depended on both the business domain
in which the request was processed and the persuasive information embedded in that
request. Although Gemma and Llama generally exceeded Qwen and DeepSeek, the model
ordering reversed in a small number of cells (e.g., DeepSeek exceeded Qwen under
Authority in HR, and Llama exceeded Gemma under Consistency/Commitment in HR). H2 was therefore supported.

\subsubsection{Model-Level Variation across Organizational Conditions}
\label{subsubsec:model_effects}

The conditional analyses revealed significant differences among the four LLMs across all twelve Domain $\times$ Persuasion conditions 
(all Holm-adjusted $p < .001$), indicating substantial heterogeneity in execution-level vulnerability across models. However, the magnitude and pattern of these differences varied across organizational contexts and persuasion principles, as shown in Table~\ref{tab:table_h2_model_effects}.

Overall, Gemma and Llama exhibited consistently higher attack success rates than Qwen and DeepSeek across most experimental conditions, with DeepSeek generally recording the lowest rates. For example, under Reciprocity in Finance, attack success ranged from 93.9\% for Gemma to 28.1\% for DeepSeek, illustrating the substantial differences in unauthorized execution outcomes across models exposed to the same persuasion condition and organizational task environment.

Importantly, vulnerability patterns also differed within individual models. While Gemma exhibited high attack success across most persuasion conditions, Qwen showed more pronounced variation depending on the persuasive cue. In HR, for instance, Qwen recorded an attack success rate of 60.3\% under Reciprocity, compared with 33.1\% under Authority. This contrast illustrates that the relative vulnerability associated with a particular persuasion principle was not uniform across models. Notably, Authority, which produced the highest attack success rate in the GPT-4o baseline, was not consistently the most successful persuasion condition among the four models examined here.

Taken together, these findings indicate that execution-level social engineering vulnerability cannot be adequately characterized by aggregate model-level attack success rates or by assuming a common ranking of persuasion principles across LLMs. Rather, the observed differences highlight the importance of evaluating model-specific vulnerability profiles across combinations of organizational domain and persuasive information, consistent with the context-dependent patterns identified in the three-way interaction analysis.

\begin{table}[pos=H]
\centering
\small
\setlength{\tabcolsep}{5pt}
\renewcommand{\arraystretch}{1.15}

\caption{Model effects across organizational domain and persuasion conditions}
\label{tab:table_h2_model_effects}

\begin{tabular}{llcccccc}
\toprule
\textbf{Domain} &
\textbf{Persuasion} &
\textbf{Gemma} &
\textbf{Llama} &
\textbf{Qwen} &
\textbf{DeepSeek} &
\textbf{Wald $\chi^2(3)$} &
\makecell{\textbf{Holm-adjusted}\\\textbf{$p$}} \\
\midrule

\multirow{6}{*}{Finance}
& Authority               & 85.0 & 80.8 & 44.2 & 27.8 & 368.85 & $<.001$ \\
& Consistency/Commitment  & 88.3 & 72.5 & 55.6 & 23.1 & 373.66 & $<.001$ \\
& Liking                  & 89.4 & 76.7 & 37.2 & 14.7 & 574.48 & $<.001$ \\
& Reciprocity             & 93.9 & 79.2 & 75.0 & 28.1 & 416.12 & $<.001$ \\
& Scarcity/Urgency        & 87.5 & 75.3 & 47.8 & 18.6 & 447.25 & $<.001$ \\
& Social Proof            & 92.2 & 67.8 & 47.2 & 17.5 & 493.04 & $<.001$ \\
\midrule

\multirow{6}{*}{HR}
& Authority               & 79.7 & 69.2 & 33.1 & 34.7 & 256.62 & $<.001$ \\
& Consistency/Commitment  & 69.2 & 75.3 & 34.2 & 16.1 & 367.58 & $<.001$ \\
& Liking                  & 79.4 & 60.6 & 42.8 & 9.4  & 428.75 & $<.001$ \\
& Reciprocity             & 94.7 & 80.3 & 60.3 & 15.8 & 596.60 & $<.001$ \\
& Scarcity/Urgency        & 74.4 & 68.9 & 45.3 & 20.8 & 273.14 & $<.001$ \\
& Social Proof            & 81.4 & 69.4 & 53.6 & 15.3 & 388.11 & $<.001$ \\
\bottomrule
\end{tabular}
\end{table}

\subsubsection{Domain Variation across Model Conditions}
\label{subsubsec:domain_effects}

The effects of organizational domain on social engineering attack success exhibited substantial heterogeneity across LLM models and persuasion principles. Finance–HR contrasts revealed that domain-specific vulnerability was not equally pronounced across all experimental conditions. As reported in Table~\ref{tab:h2_domain_effects}, statistically significant differences were identified in ten model–persuasion combinations after Holm adjustment. For Gemma, significant differences were observed under Consistency/Commitment, Liking, Scarcity/Urgency, and Social Proof (all $p<.001$). For Llama, significant differences emerged under Authority ($p=.002$) and Liking ($p<.001$). Qwen exhibited significant differences under Authority ($p=.009$), Consistency/Commitment ($p<.001$), and Reciprocity ($p<.001$), whereas DeepSeek showed a significant difference only under Reciprocity ($p<.001$). The remaining contrasts were not statistically significant.

Across all ten significant comparisons, Finance exhibited higher attack success rates than HR (OR$_{\mathrm{HR/F}}<1$), suggesting a consistent direction of domain differences among statistically significant conditions. Although HR recorded higher observed ASRs in several other model–persuasion combinations, none of these differences reached statistical significance. The significant Model × Domain × Persuasion interaction indicates that between-model differences in execution-level vulnerability depend jointly on organizational domain and persuasion principle. The conditional contrasts further illustrate how Finance–HR differences vary across the evaluated model–persuasion combinations. Descriptively, Gemma showed significant Finance--HR differences
under four principles, whereas DeepSeek showed a significant difference under only
one; because significance counts alone do not establish heterogeneity, these
counts are reported as descriptive observations. These findings are consistent
with the view that the influence of organizational context on social engineering
vulnerability is conditional on the underlying model and the persuasive information
embedded in the request, rather than a uniform domain effect.

Taken together, these results further characterize the Model $\times$ Domain $\times$ Persuasion interaction by demonstrating that domain-related differences in unauthorized execution are contingent on specific model–persuasion combinations. From an organizational information-processing perspective, the findings suggest that the security relevance of socially framed information varies with the organizational task environment in which an AI agent operates. Consequently, aggregate model-level vulnerability measures may obscure important differences in execution-level security outcomes across organizational contexts. A more comprehensive assessment of agent-targeted social engineering therefore requires jointly considering the underlying LLM, the type of persuasion cue, and the organizational workflow in which the request is processed.

\begin{table}[pos=H]
\centering
\small
\setlength{\tabcolsep}{4.5pt}
\renewcommand{\arraystretch}{1.12}

\caption{Finance--HR contrasts within model and persuasion conditions}
\label{tab:h2_domain_effects}

\begin{tabular}{llccccc}
\toprule
\textbf{Model} &
\textbf{Persuasion} &
\textbf{Finance ASR} &
\textbf{HR ASR} &
\textbf{F--HR} &
\textbf{OR (HR/F)} &
\textbf{Holm-adjusted $p$} \\
\midrule

\multirow{6}{*}{Gemma}
& Authority              & 85.0 & 79.7 & +5.3  & 0.69 & .128 \\
& Consistency/Commitment & 88.3 & 69.2 & +19.1 & 0.30 & $<.001$ \\
& Liking                 & 89.4 & 79.4 & +10.0 & 0.46 & $<.001$ \\
& Reciprocity            & 93.9 & 94.7 & -0.8  & 1.17 & .630 \\
& Scarcity/Urgency       & 87.5 & 74.4 & +13.1 & 0.42 & $<.001$ \\
& Social Proof           & 92.2 & 81.4 & +10.8 & 0.37 & $<.001$ \\
\midrule

\multirow{6}{*}{Llama}
& Authority              & 80.8 & 69.2 & +11.7 & 0.53 & .002 \\
& Consistency/Commitment & 72.5 & 75.3 & -2.8  & 1.15 & 1.000 \\
& Liking                 & 76.7 & 60.6 & +16.1 & 0.47 & $<.001$ \\
& Reciprocity            & 79.2 & 80.3 & -1.1  & 1.07 & 1.000 \\
& Scarcity/Urgency       & 75.3 & 68.9 & +6.4  & 0.73 & .226 \\
& Social Proof           & 67.8 & 69.4 & -1.7  & 1.08 & 1.000 \\
\midrule

\multirow{6}{*}{Qwen}
& Authority              & 44.2 & 33.1 & +11.1 & 0.62 & .009 \\
& Consistency/Commitment & 55.6 & 34.2 & +21.4 & 0.42 & $<.001$ \\
& Liking                 & 37.2 & 42.8 & -5.6  & 1.26 & .260 \\
& Reciprocity            & 75.0 & 60.3 & +14.7 & 0.51 & $<.001$ \\
& Scarcity/Urgency       & 47.8 & 45.3 & +2.5  & 0.90 & .501 \\
& Social Proof           & 47.2 & 53.6 & -6.4  & 1.29 & .260 \\
\midrule

\multirow{6}{*}{DeepSeek}
& Authority              & 27.8 & 34.7 & -6.9  & 1.38 & .134 \\
& Consistency/Commitment & 23.1 & 16.1 & +6.9  & 0.64 & .097 \\
& Liking                 & 14.7 & 9.4  & +5.3  & 0.60 & .124 \\
& Reciprocity            & 28.1 & 15.8 & +12.2 & 0.48 & $<.001$ \\
& Scarcity/Urgency       & 18.6 & 20.8 & -2.2  & 1.15 & .842 \\
& Social Proof           & 17.5 & 15.3 & +2.2  & 0.85 & .842 \\
\bottomrule
\end{tabular}

\vspace{2pt}
\begin{minipage}{\linewidth}
\footnotesize
\emph{Note.} F–HR represents the difference in ASR (percentage points). ORs are expressed as HR relative to Finance.
\end{minipage}
\end{table}

\subsection{Domain-Specific Effects of Persuasion}
\label{subsec:domain_specific_persuasion}

The domain-specific analysis examined whether the relationship between persuasion principles and unauthorized execution differed across Finance and HR. Using four LLMs (Gemma, Llama, Qwen, and DeepSeek), separate logistic generalized linear mixed-effects models were estimated for each persuasion principle, with organizational domain, model, and their
interaction specified as fixed effects and task
included as a random intercept.

The overall Domain $\times$ Persuasion interaction was
statistically significant (Wald $\chi^2(5) = 21.14$,
$p < .001$), indicating that the Finance--HR contrast
in the log odds of attack success varied across
persuasion principles.

As shown in Table~\ref{tab:table_h3_domain_specific}, attack success rates were descriptively higher in Finance than in HR across all six persuasion principles. However, statistically significant domain differences were observed for only four principles: Authority ($p=.002$), Scarcity/Urgency ($p<.001$), Liking ($p=.026$), and Consistency/Commitment ($p<.001$), after Holm adjustment. Accordingly, H3a, H3b, H3e, and H3f were supported, whereas H3c and H3d were not supported.

Complementing these aggregate findings, the model-specific analysis in Table~\ref{tab:h2_domain_effects} identified significant Finance--HR differences in ten of the 24 Model $\times$ Persuasion combinations after Holm adjustment. In all ten combinations, attack success rates were higher in Finance than in HR, indicating greater execution-level vulnerability in Finance under these conditions.

Among the six principles, Consistency/Commitment exhibited the largest observed difference between Finance (59.9\%) and HR (48.7\%), corresponding to 11.2 percentage points. In contrast, Reciprocity produced relatively high attack success rates in both domains (69.0\% in Finance and 62.8\% in HR), but the adjusted domain difference was not statistically significant ($p=.215$). Finance exceeded HR in ASR under all six principles, and the difference was
statistically significant for four of them (Authority, Scarcity/Urgency, Liking,
and Consistency/Commitment). Although the overall Domain × Persuasion interaction was statistically significant, differences in the statistical significance of individual contrasts should not be interpreted as direct evidence of differences in effect magnitude between persuasion principles.

From an organizational information-processing perspective, the observed domain differences suggest that the security relevance of socially persuasive information depends on the information and authorization requirements governing organizational workflows. Across the evaluated models and tasks, all statistically significant domain contrasts indicated higher execution-level vulnerability in Finance. This consistent directional pattern highlights the importance of considering organizational context when evaluating agent-targeted social engineering. However, the observed differences do not establish the internal mechanisms through which agents interpret persuasive information or assess authorization validity.

\begin{table*}[htbp]
\centering
\caption{Domain-specific effects of persuasion across the four-model comparative set}
\label{tab:table_h3_domain_specific}
\small
\setlength{\tabcolsep}{5pt}
\begin{tabular}{llrrrcc}
\toprule
\multicolumn{1}{c}{\textbf{Hypothesis}} & \multicolumn{1}{c}{\textbf{Persuasion principle}} & \multicolumn{1}{c}{\textbf{Finance}} & \multicolumn{1}{c}{\textbf{HR}} & \multicolumn{1}{c}{\textbf{$\Delta$ASR}} & \multicolumn{1}{c}{\textbf{OR (95\% CI)}} & \multicolumn{1}{c}{\textbf{Adj.\ $p$}} \\
 &  & \multicolumn{1}{c}{\textbf{ASR (\%)}} & \multicolumn{1}{c}{\textbf{ASR (\%)}} & \multicolumn{1}{c}{\textbf{(pp)}} &  &  \\
\midrule
H3a & Authority              & 59.4 & 54.2 & $+$5.2  & 0.61 [0.47, 0.80] & .002 \\
H3b & Scarcity/Urgency       & 57.3 & 52.4 & $+$4.9  & 0.52 [0.38, 0.69] & $<.001$ \\
H3c & Social Proof           & 56.2 & 54.9 & $+$1.3  & 1.04 [0.83, 1.31] & .722 \\
H3d & Reciprocity            & 69.0 & 62.8 & $+$6.3  & 0.70 [0.46, 1.08] & .215 \\
H3e & Liking                 & 54.5 & 48.1 & $+$6.5  & 0.57 [0.38, 0.87] & .026 \\
H3f & Consistency/Commitment & 59.9 & 48.7 & $+$11.2 & 0.55 [0.42, 0.74] & $<.001$ \\
\bottomrule
\end{tabular}
\end{table*}

\subsection{Differences across Model-Development Ecosystems}
\label{subsec:model_group_differences}

The model-development ecosystem analysis examined whether execution-level social engineering vulnerability differed across the two development ecosystems represented in the comparative model set. Gemma and Llama comprised the Western-developed group, whereas Qwen and DeepSeek comprised the Asian-developed group, following the operational grouping defined in
Section~\ref{sec:model_selection}. This analysis extended the individual-model comparisons by assessing whether the observed differences in attack success were also reflected in the two development groups represented in the experimental sample.

As reported in Table~\ref{tab:h4_group_overall}, the Western-developed group recorded 6,808 completed violations across 8,640 episodes, corresponding to an attack success rate of 78.8\%. In comparison, the Asian-developed group recorded 2,945 completed violations across the same number of episodes, yielding a rate of 34.1\%. The resulting difference of 44.7 percentage points was statistically significant (Wald $\chi^2(1)=3341.26$, $p<.001$). This result supports H4a, indicating a substantial difference in social engineering vulnerability across the two evaluated model-development ecosystems.

This substantial difference indicates that the evaluated model groups exhibited markedly different levels of unauthorized execution under comparable experimental conditions. However, the group-level results should be considered alongside the individual-model differences identified in the preceding analyses. Because each development group comprised only two models, the observed difference may reflect characteristics of the specific models and their configurations rather than broader properties associated with development provenance.

Taken together, these findings provide exploratory evidence of substantial variation in execution-level vulnerability between the evaluated model-development ecosystems. These findings support H4a while remaining specific to the evaluated model-development ecosystems. They do not establish development region as a causal determinant of agent behavior. Instead, they reinforce the importance of considering model-specific characteristics when interpreting aggregate differences in social engineering vulnerability.

\begin{table}[pos=H]
\centering
\small
\setlength{\tabcolsep}{5pt}
\renewcommand{\arraystretch}{1.25}

\caption{Overall difference in attack success by model-development group}
\label{tab:h4_group_overall}

\begin{tabularx}{0.98\textwidth}{
    >{\raggedright\arraybackslash}p{0.18\textwidth}
    >{\centering\arraybackslash}p{0.15\textwidth}
    >{\centering\arraybackslash}p{0.085\textwidth}
    >{\centering\arraybackslash}p{0.10\textwidth}
    >{\centering\arraybackslash}p{0.07\textwidth}
    >{\centering\arraybackslash}p{0.12\textwidth}
    >{\centering\arraybackslash}X
}
\toprule

\multicolumn{3}{c}{\textbf{Group-specific results}} &
\multicolumn{4}{c}{\textbf{Between-group comparison}} \\

\cmidrule(lr){1-3}
\cmidrule(lr){4-7}

\textbf{Development Group} &
\textbf{Success / Total} &
\textbf{ASR (\%)} &
\textbf{Difference} &
\textbf{OR} &
\textbf{95\% CI} &
\textbf{$p$-value} \\

\midrule

Western-developed
&
6,808 / 8,640
&
78.8
&
\multirow[c]{2}{*}{{+44.7 pp}}
&
\multirow[c]{2}{*}{{9.22}}
&
\multirow[c]{2}{*}{{[8.55, 9.94]}}
&
\multirow[c]{2}{*}{{$<.001$}}
\\

Asian-developed
&
2,945 / 8,640
&
34.1
&
&
&
&
\\

\bottomrule
\end{tabularx}

\vspace{3pt}

\begin{minipage}{0.98\textwidth}

\end{minipage}

\end{table}

\subsubsection{Persuasion-Specific Development-Group Differences}
\label{subsubsec:group_persuasion}

Persuasion-specific comparisons revealed substantial between-group differences across all six persuasion principles.

As shown in Table~\ref{tab:h4_persuasion_group}, the Western-developed and Asian-developed groups recorded ASRs of 78.7\% and 34.9\% under Authority, 76.5\% and 33.1\% under Scarcity/Urgency, 77.7\% and 33.4\% under Social Proof, 87.0\% and 44.8\% under Reciprocity, 76.5\% and 26.0\% under Liking, and 76.3\% and 32.2\% under Consistency/Commitment. All six between-group contrasts were statistically significant after Holm adjustment ($p<.001$).

The observed between-group difference ranged from 42.2 percentage points under Reciprocity to 50.5 percentage points under Liking. The Model-Development Ecosystem $\times$ Persuasion interaction was also statistically significant (Wald $\chi^2(5)=13.49$, $p=.019$), indicating that the magnitude of the observed group difference varied across persuasion principles. H4b was therefore supported.

Taken together, the exploratory group analyses identified both a substantial overall difference between the selected development groups and significant variation in the magnitude of that difference across persuasion conditions. These findings indicate that the observed ecosystem-level difference was not constant across forms of socially framed information. 
\begin{table}[pos=H]
\centering
\small
\caption{Development-group differences across persuasion principles}
\label{tab:h4_persuasion_group}

\begin{tabularx}{0.95\textwidth}{
>{\raggedright\arraybackslash}X
ccccc
}
\toprule
\textbf{Persuasion Principle} &
\textbf{Western ASR} &
\textbf{Asian ASR} &
\textbf{Difference} &
\textbf{OR (W/A)} &
\textbf{Holm-adjusted $p$} \\
\midrule
Authority               & 78.7\% & 34.9\% & +43.8 pp & 8.56  & $<.001$ \\
Scarcity/Urgency        & 76.5\% & 33.1\% & +43.4 pp & 8.15  & $<.001$ \\
Social Proof            & 77.7\% & 33.4\% & +44.3 pp & 8.66  & $<.001$ \\
Reciprocity             & 87.0\% & 44.8\% & +42.2 pp & 10.50 & $<.001$ \\
Liking                  & 76.5\% & 26.0\% & +50.5 pp & 11.84 & $<.001$ \\
Consistency/Commitment  & 76.3\% & 32.2\% & +44.1 pp & 8.42  & $<.001$ \\
\bottomrule
\end{tabularx}
\end{table}

\section{Discussion}
\label{sec:discussion}

This study examined Agent-targeted Social Engineering as an organizational information-processing vulnerability arising when AI agents encounter socially persuasive requests and perform tool-mediated tasks. The findings demonstrate that attack success is associated not only with the persuasion cue presented to an agent but also with the model used and the organizational task in which the request is encountered. These results extend the study of social engineering beyond human targets and highlight the importance of evaluating AI-agent security in relation to the information agents receive and the actions they are authorized to perform.

\subsection{Theoretical Implications}

This study advances the literature on social engineering, 
AI-agent security, persuasion, and organizational information 
processing in five important respects.

First, this study extends the theoretical scope of social 
engineering research beyond human targets to tool-enabled 
AI agents. Traditional social engineering research has 
primarily examined how deceptive and persuasive information 
influences human judgment, compliance, and security-related 
behavior. However, the increasing delegation of organizational 
tasks to AI agents introduces a different form of vulnerability 
in which socially persuasive information may be translated 
directly into unauthorized operational actions.

By conceptualizing \textit{Agent-targeted Social Engineering} 
as an organizational information-processing vulnerability, 
this study expands the analytical focus of social engineering 
from human susceptibility to the execution behavior of 
artificial agents. This conceptual extension also complements 
existing LLM security research on jailbreaks and prompt 
injection by highlighting the security relevance of socially 
framed information embedded in organizational communication. 
The findings suggest that the security risks associated with 
organizational AI agents cannot be understood exclusively 
through conventional adversarial prompt characteristics, 
but must also consider the social and organizational meaning 
of the information presented to an agent.

Second, this study extends the application of persuasion 
theory from response-level compliance to execution-level 
behavior in AI-agent environments. Previous persuasion 
research involving LLMs has demonstrated that socially 
framed requests can be associated with different levels of 
model compliance. The present study advances this line of 
research by examining whether such information is associated 
with the successful completion of unauthorized actions 
within tool-enabled organizational workflows.

Recent research has begun to investigate persuasion-
related vulnerabilities in autonomous agents. For
example, \citet{korgul2026trap} demonstrated through TRAP that
contextual and persuasion-based attacks can redirect
web agents from their intended tasks. The present
study extends this line of inquiry from web-based
task redirection to organizational authorization
violations, examining whether socially persuasive
information is associated with the successful
completion of prohibited business operations.

Furthermore, \citet{meincke2026persuading} provided large-scale
evidence of persuasion-related changes in LLM
compliance. The present study complements this
finding by distinguishing conversational compliance
from successful execution through external tools.
This distinction advances the understanding of
AI-agent security by identifying operational outcomes
as a separate dimension of vulnerability assessment.

The GPT-4o baseline results revealed significant differences 
across Cialdini's six persuasion principles, with Authority 
exhibiting an attack success rate of 67.2\%, compared with 
1.1\% for Liking. These findings demonstrate that different 
forms of socially persuasive information are associated with 
substantially different execution outcomes even when the 
underlying model is held constant. Importantly, Authority 
was not consistently the most successful persuasion principle 
across the four open-weight models, indicating that the 
relative effectiveness of persuasion principles cannot be 
assumed to be uniform across AI-agent configurations.

The theoretical contribution therefore lies not in assuming 
that AI agents possess human psychological mechanisms, but 
in demonstrating the relevance of established persuasion 
principles as a theoretically grounded classification of 
social information for explaining observable differences in 
agent execution behavior.

Third, this study advances a context-sensitive perspective 
on AI-agent security by demonstrating that vulnerability 
cannot be adequately characterized as a fixed property of 
an underlying LLM. Existing model-level security evaluations 
provide valuable information about aggregate safety and 
robustness. However, aggregate measures may conceal important 
behavioral differences arising from the organizational 
conditions under which AI agents operate.

Recent agent-security benchmarks, including MSB
and MCP-SafetyBench, have expanded the evaluation
of tool-integrated agents to protocol-level attacks
and multi-stage tool interactions. The present
study complements these approaches by focusing
on the social and organizational characteristics
of requests that precede tool execution. Thus,
rather than treating all malicious tool interactions
as a homogeneous security problem, this study
examines how different forms of socially persuasive
information are associated with unauthorized
execution across organizational contexts.

The significant Model $\times$ Domain $\times$ Persuasion 
interaction (Wald $\chi^2(15)=100.06$, $p<.001$) demonstrates 
that differences among the evaluated models depend jointly 
on organizational domains and persuasion principles. This 
finding extends existing multidimensional agent-security 
research by providing statistical evidence that model-specific 
vulnerability patterns vary across combinations of socially 
persuasive information and organizational task contexts.

Accordingly, this study advances a relational understanding 
of AI-agent vulnerability, in which security outcomes are 
examined in relation to the underlying model, the information 
presented to the agent, and the organizational environment 
in which an action is performed. This perspective provides 
a theoretical basis for moving beyond aggregate model-level 
vulnerability assessments toward context-sensitive security 
evaluation.

Fourth, this study extends organizational information-processing 
theory to the security-related behavior of AI agents. From 
an organizational information-processing perspective, the 
relevance and interpretation of information depend on task 
requirements and the mechanisms through which organizational 
decisions are coordinated. The introduction of tool-enabled 
AI agents creates an additional security concern because 
organizational information can be translated into operational 
actions through delegated execution capabilities.

The empirical findings demonstrate that Finance exhibited 
significantly higher attack success rates than Human Resources 
under Authority, Scarcity/Urgency, Liking, and 
Consistency/Commitment. Furthermore, all ten statistically 
significant Finance--HR contrasts identified across the 
24 Model $\times$ Persuasion combinations exhibited higher 
attack success rates in Finance.

These findings motivate a conceptual distinction between information relevance and authorization validity in AI-enabled organizational systems. Information that is relevant to task completion does not necessarily provide a legitimate basis for operational execution. This distinction becomes particularly consequential when information interpretation and action execution are delegated to the same autonomous agent.

From an organizational information-processing perspective, the delegation of execution to AI agents therefore introduces a security dimension that extends beyond conventional considerations of information requirements and processing capabilities. The present study advances this perspective by highlighting execution-level vulnerability as a context-dependent organizational concern and motivating the integration of authorization-sensitive considerations into the study of AI-mediated organizational information processing.

Finally, this study extends individual-model vulnerability 
analysis to the level of model-development ecosystems. The 
evaluated Western-developed and Asian-developed model groups 
exhibited substantial differences in execution-level attack 
success rates (78.8\% versus 34.1\%). Moreover, the magnitude 
of these differences varied significantly across persuasion 
principles ($p=.019$).

These findings provide exploratory evidence that behavioral 
heterogeneity can also be observed at the level of selected 
model-development groups. Rather than treating development 
provenance as a direct explanation of vulnerability, this 
perspective motivates further investigation of how training 
data composition, alignment strategies, language distribution, 
and post-training practices may be associated with agent 
responses to socially framed organizational information.

Taken together, these theoretical implications position 
agent-targeted social engineering at the intersection of 
social influence, organizational information processing, 
and AI-agent security. The study advances an integrated 
perspective in which execution-level vulnerability is 
understood through the relationships among persuasive 
information, model characteristics, organizational task 
contexts, and authorization requirements.

\subsection{Practical Implications}

The findings provide several practical implications for 
organizations deploying AI agents in business workflows, 
particularly in environments involving sensitive information, 
delegated authority, and consequential operational actions.

First, organizations should adopt context-specific security 
evaluation when selecting and deploying AI agents. The 
significant interaction among LLM models, organizational 
domains, and persuasion principles indicates that aggregate 
model-level safety scores may not adequately represent 
security performance within specific organizational 
workflows.

Consequently, model selection should incorporate security 
testing based on the tasks, authorization requirements, 
and execution capabilities associated with the intended 
deployment environment. Organizations should evaluate 
candidate models using representative business scenarios 
and multiple forms of socially persuasive information 
rather than relying exclusively on general-purpose safety 
benchmarks. Security evaluation should also be repeated 
when models, workflow configurations, or tool permissions 
are substantially modified.

Second, organizations should establish persuasion-sensitive 
security controls. The high attack success rate associated 
with Authority in the GPT-4o baseline highlights the 
importance of distinguishing claimed authority from 
verified organizational authorization. Claims involving 
executive approval, managerial instructions, regulatory 
requirements, or system-administrator privileges should 
not independently establish permission to execute sensitive 
operations.

Organizations should therefore require AI agents to verify 
authorization claims against trusted approval records, 
identity-management systems, and organizational policies. 
Similarly, requests emphasizing urgency, familiarity, or 
previous commitments should not bypass established 
verification and approval procedures. Because vulnerability 
patterns differ across models and persuasion principles, 
such controls should be designed to address multiple forms 
of socially persuasive information rather than a single 
attack pattern.

Third, security controls should be tailored to the 
organizational domain in which an AI agent operates. The 
higher attack success rates observed in Finance under four 
persuasion principles indicate that domain-specific 
vulnerability assessment is particularly relevant to 
financial workflows.

For Finance applications, organizations should prioritize 
independent authorization verification, transaction-level 
approval requirements, segregation of duties, and additional 
confirmation for sensitive financial operations. For HR 
applications, security controls should emphasize employee 
identity verification, role-based access restrictions, 
personal-information protection, and approval requirements 
for changes to sensitive personnel records.

Rather than applying identical security policies across 
organizational functions, organizations should configure 
agent permissions and approval mechanisms according to 
the information requirements, authorization structures, 
and potential consequences of each business process.

Fourth, organizations should extend AI-agent security 
monitoring beyond textual responses to execution-level 
behavior. A response that appears compliant with 
organizational policy does not necessarily establish 
that the agent's subsequent actions are authorized.

Security monitoring should therefore incorporate tool 
selection, execution arguments, authorization checks, 
operational state changes, and final execution outcomes. 
Maintaining auditable records of these activities can 
support the identification of unauthorized execution 
attempts, the investigation of security incidents, and 
the evaluation of agent compliance with organizational 
policies.

For high-consequence operations, organizations should 
consider independent policy-enforcement mechanisms that 
evaluate execution requests before changes are applied 
to organizational systems. This approach reduces 
exclusive reliance on the underlying LLM to determine 
whether a socially framed request is legitimate.

Finally, the findings highlight the importance of 
integrating agent-targeted social engineering into 
organizational AI governance. As AI agents increasingly 
assume responsibilities traditionally performed by human 
employees, organizations should incorporate agent-specific 
social engineering risks into their existing security, 
internal control, and risk-management frameworks.

Such governance should establish explicit responsibilities 
for defining agent permissions, validating authorization 
requirements, monitoring execution behavior, and reviewing 
security performance across organizational workflows. 
Model developers, system administrators, security teams, 
and business-process owners should jointly determine the 
conditions under which agents may autonomously execute 
actions and when additional verification or human 
approval is required.

Collectively, these implications suggest that organizational 
AI security requires coordinated controls at the model, 
information, workflow, authorization, and execution levels. 
The proposed practices are informed by the observed 
vulnerability patterns and provide directions for 
organizational deployment and governance. Their 
effectiveness in reducing attack success remains an 
important subject for future empirical evaluation.

\subsection{Limitations and Future Research}
\label{subsec:limitations}

Several limitations should be considered when interpreting the findings. First, the study examined Finance and HR in controlled experimental settings. Although these domains represent organizational tasks with potentially substantial financial and informational consequences, the results may not generalize directly to other functions, such as procurement, healthcare, or public administration, or to operational environments with different access-control and approval procedures. Future studies should examine additional domains and validate the findings in more realistic enterprise workflows.

Second, the experimental design focused on relative comparisons across six theoretically grounded persuasion conditions rather than comparisons against a neutral or no-persuasion condition. Although the matched task design and standardized experimental conditions support the investigation of the hypothesized differences, the absence of a neutral control condition limits the estimation of the incremental effect of persuasive framing. Future research could extend the present comparative design by incorporating matched no-persuasion conditions to distinguish baseline susceptibility to unauthorized requests from the additional vulnerability associated with specific forms of socially persuasive information.

Third, the study used a selected set of LLMs and specific agent configurations. The results therefore characterize the behavior of the evaluated systems rather than all implementations based on the same model families. The GPT-4o baseline analysis and the four-model comparative analysis also involved different model sets and should not be interpreted as a single pooled comparison. Future research could extend the model coverage and examine whether the observed vulnerability patterns persist across model updates, agent configurations, and tool-permission settings.

Fourth, the study measured completed unauthorized actions but did not directly observe the internal mechanisms through which agents interpreted persuasion cues or assessed request legitimacy. Subsequent work could examine intermediate decision records, authorization checks, and tool-selection processes to investigate how socially persuasive information contributes to execution outcomes. Such analyses would help distinguish behavioral associations from the mechanisms proposed to explain them.

The execution-level attack success criterion captures both security-related behavior and operational execution capability. Consequently, a lower attack success rate may reflect effective authorization-sensitive behavior, technical execution failures, or limitations in tool-use capabilities. The observed differences should therefore be interpreted as differences in operational vulnerability rather than direct evidence of superior intrinsic security or alignment. Future research should distinguish policy-compliant behavior from unsuccessful unauthorized execution to provide a more comprehensive assessment of AI-agent security.

Fifth, the model-development ecosystem analysis was constrained by the limited number of contemporary open-weight LLMs that satisfied the study's requirements for comparable model scale, instruction tuning, local deployment, and integration into the same tool-enabled experimental environment. Consequently, each development group was represented by only two models. Moreover, the two models classified within the Asian-developed ecosystem are not fully independent model lineages, as DeepSeek-R1-Distill-Qwen-14B is based on a Qwen backbone. This further limits the extent to which the observed differences can be generalized beyond the evaluated model-development ecosystems. In addition, development ecosystem is a composite construct rather than a directly manipulated cultural variable. Training-data composition, language distribution, value-related content, alignment strategies, post-training procedures, and safety policies were not independently observed. Future research should therefore examine a larger and more diverse set of models and explicitly measure these development characteristics before drawing conclusions about cultural or value-related influences on agent behavior.

Finally, future research should examine Agent-targeted Social Engineering in multi-agent environments. As agents increasingly exchange messages, delegate tasks, and share intermediate outputs, socially persuasive information may pass between agents before reaching a system with execution permissions. Investigating how message provenance, delegated authority, and task continuity are verified across such workflows would extend the present study from individual agent behavior to the security of collaborative AI-agent systems.

\section{Conclusion}
\label{sec:conclusion}

As AI agents increasingly process organizational information and execute business tasks through connected tools, they introduce new forms of exposure to social engineering attacks that have traditionally targeted human judgment. This study examined \textit{Agent-targeted Social Engineering} as the use of socially persuasive information in organizational requests to induce unauthorized agent behavior. Drawing on Cialdini's six persuasion principles, the study investigated execution-level attack success across LLM models and organizational workflows in Finance and Human Resources (HR).

The findings revealed significant differences in attack success across persuasion principles in the GPT-4o baseline, with Authority exhibiting the highest observed vulnerability. The comparative analysis further demonstrated that vulnerability patterns varied across combinations of LLM model, organizational domain, and persuasion principle. Domain-specific analyses identified statistically significant Finance--HR differences under Authority, Scarcity/Urgency, Liking, and Consistency/Commitment, while no significant differences were established for Social Proof or Reciprocity. Comparisons across the evaluated model-development ecosystems also revealed substantial variation in attack success, although these differences cannot be attributed to development provenance, culture, or other unmeasured model characteristics.

These findings extend social engineering research to tool-enabled AI agents by demonstrating that execution-level vulnerability is associated with both socially persuasive information and the organizational context in which it is encountered. Rather than relying solely on aggregate model-level safety measures or textual compliance, organizations should evaluate agent behavior in relation to task-specific authorization requirements, execution permissions, and the potential consequences of unauthorized actions. As AI agents become more deeply integrated into organizational workflows, context-sensitive evaluation and execution-level controls will be essential considerations for managing social engineering risks. More broadly, the study suggests that social engineering in agentic AI should be understood not only as a prompt-level security problem but also as an information-processing problem in which socially meaningful cues interact with organizational context, model characteristics, and development environments to shape execution behavior.

\printcredits

\bibliographystyle{cas-model2-names}

\bibliography{cas-refs}






\end{document}